\documentclass[a4paper]{aidata}
\usepackage{amsmath,float}
\usepackage{fontawesome5}
\usepackage{tikz,needspace}
\titleformat{\subsubsection}{\sffamily\bfseries\fontsize{10}{12}\selectfont}{\thesubsubsection}{0.65em}{}
\titlespacing*{\subsubsection}{0pt}{6pt}{2pt}
\newif\ifrfwlive
\IfFileExists{rfw-md-index.tex}{\rfwlivetrue}{\rfwlivefalse}
\ifrfwlive
  \usepackage{markdown}
\else
  \usepackage{amssymb}
\fi
\lstdefinelanguage{yaml}{keywords={true,false,null},sensitive=false,morecomment=[l]{\#},morestring=[b]",morestring=[b]'}
\ifrfwlive
  \markdownSetup{renderers={link={\href{#3}{#1}}}}
\fi
\hypersetup{urlcolor=black}
\hypersetup{pdftitle={RoboFlywheel: Towards a Data-Centric Foundation for Embodied AI},
pdfauthor={Tao Lin, Yuxin Du, Qianli Zhang, Zile Zhong, Haoxiao Wang, Feiran Wu, Zenan Meng, Hu Wei, Cong Yan, Yanpeng Liu, Zihao Nan, Bo Zhao},bookmarksnumbered=true}
\titleformat{\section}{\sffamily\bfseries\fontsize{12.5}{16}\selectfont\color{aidataorange}}{\thesection}{0.7em}{}
\titleformat{\subsection}{\sffamily\bfseries\fontsize{11}{14}\selectfont\color{aidataorange}}{\thesubsection}{0.7em}{}
\titlespacing*{\section}{0pt}{12pt}{5pt}
\titlespacing*{\subsection}{0pt}{7pt}{3pt}
\renewcommand{\abstractinfont}{\fontsize{10}{12.6}\selectfont}
\renewcommand{\titlefont}{\fontsize{17}{21}\selectfont}
\title{RoboFlywheel: Towards a Data-Centric\\Foundation for Embodied AI}
\renewcommand{\authorfont}{\fontsize{9.4}{11.8}\selectfont}
\definecolor{coverlink}{HTML}{1A0DAB}
\newcommand{\coverlink}[2]{\href{#1}{\textcolor{coverlink}{\underline{#2}}}}
\newcommand{\modelscopeicon}{\raisebox{-0.45mm}{\includegraphics[height=2.8mm]{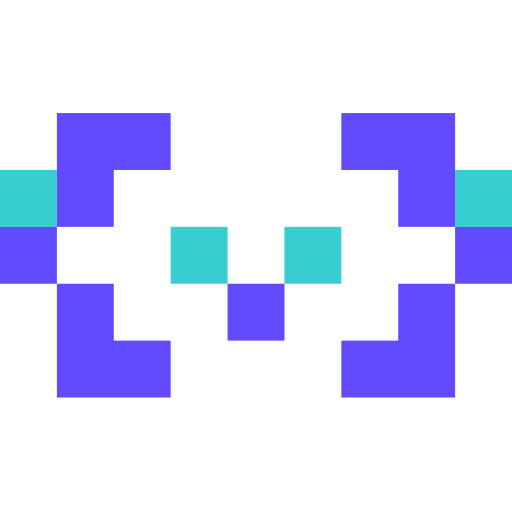}}}
\newcommand{\githubicon}{\raisebox{-0.3mm}{\faGithub}}
\renewcommand{\authorlist}{%
  {\authorfont\sffamily RoboFlywheel Team}\\[1.5mm]
  {\fontsize{8.5}{10.5}\selectfont
    \coverlink{https://roboflywheel.com/}{\faGlobe\hspace{0.8mm}roboflywheel.com}}\\[1.5mm]
  {\fontsize{8.5}{10.5}\selectfont
    \coverlink{https://www.modelscope.cn/organization/RoboFlywheel}{\modelscopeicon\hspace{0.8mm}RoboFlywheel-Dataset}\quad
    \coverlink{https://github.com/RoboFlywheel-com/RoboFlywheel-Recipe}{\githubicon\hspace{0.8mm}RoboFlywheel-Recipe}\quad
    \coverlink{https://github.com/RoboFlywheel-com/RoboFlywheel-Sim}{\githubicon\hspace{0.8mm}RoboFlywheel-Sim}}}
\newcommand{\affiliationlogo}[2][3.8mm]{\includegraphics[height=#1]{#2}}
\newcommand{\plainlogo}[2][3.8mm]{\includegraphics[height=#1]{#2}}
\newcommand{\logogroupcaption}[1]{{\fontsize{7.5}{9}\selectfont\sffamily\color{black!60} #1}}
\newcommand{\logogroupsep}{\textcolor{black!35}{\smash{\rule[-7mm]{0.4pt}{13.5mm}}}}
\renewcommand{\affiliationlist}{%
  \par\vskip 1mm
  {\color{black!35}\hrule height 0.4pt}%
  \vskip 2mm
  \begin{tabular}[t]{@{}c@{\hspace{3mm}}c@{\hspace{3mm}}c@{\hspace{3mm}}c@{\hspace{3mm}}c@{}}
    \begin{tabular}[c]{@{}c@{}}\affiliationlogo[6mm]{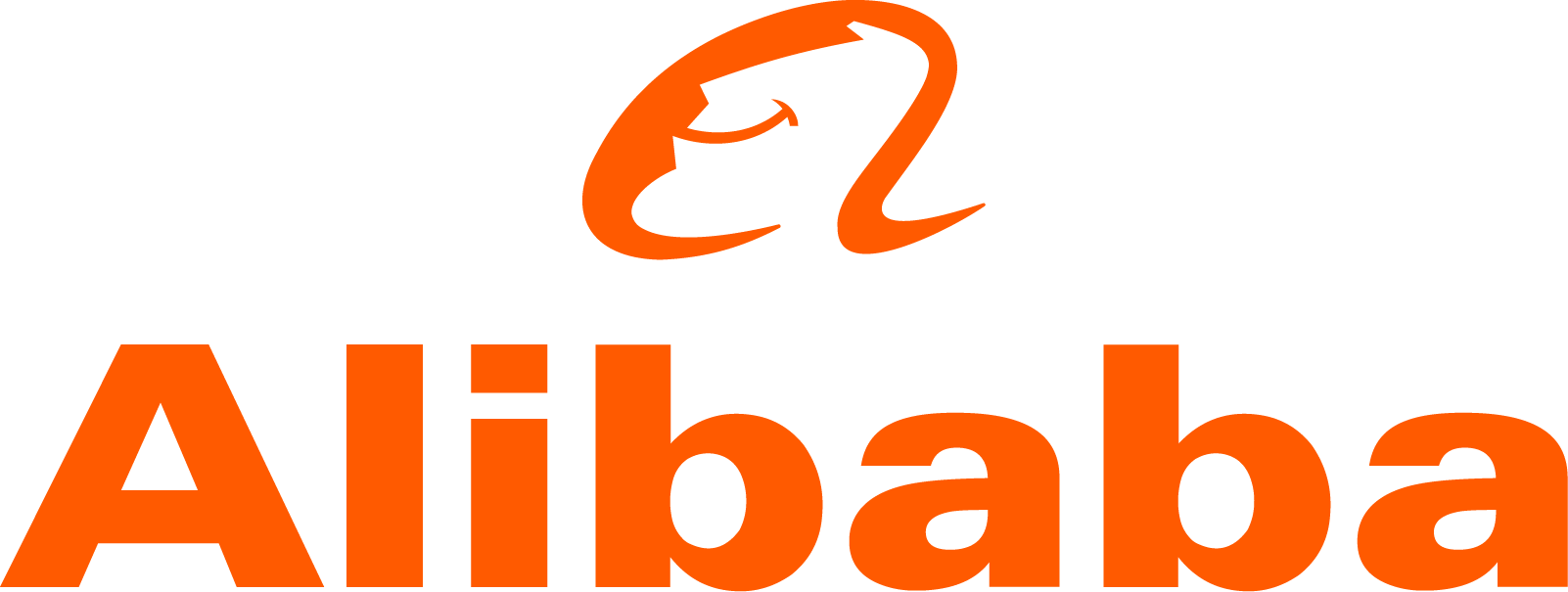}\hspace{1.5mm}\plainlogo[6mm]{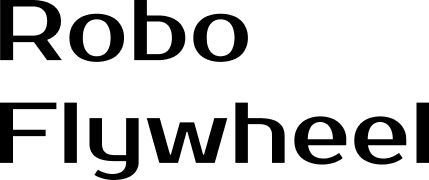}\end{tabular} &
    \logogroupsep &
    \begin{tabular}[c]{@{}c@{}}\affiliationlogo[9mm]{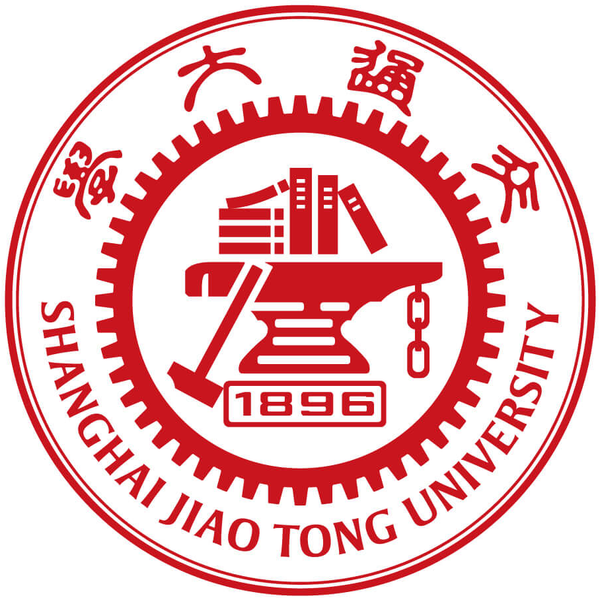}\hspace{2mm}\affiliationlogo[9mm]{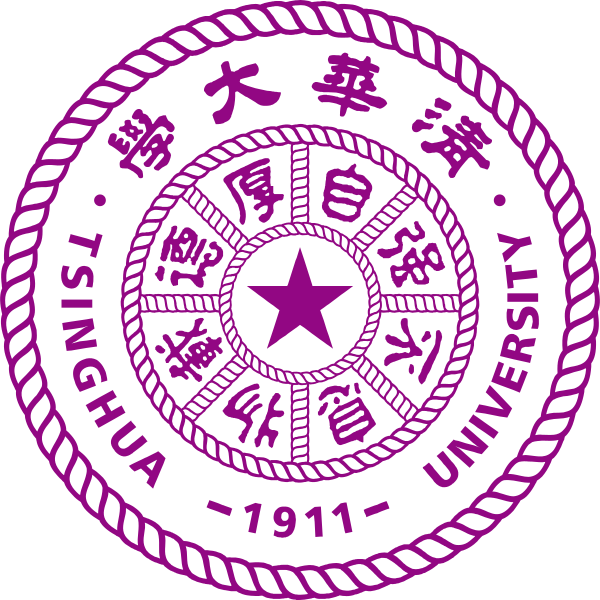}\end{tabular} &
    \logogroupsep &
    \begin{tabular}[c]{@{}c@{}}\plainlogo[2.2mm]{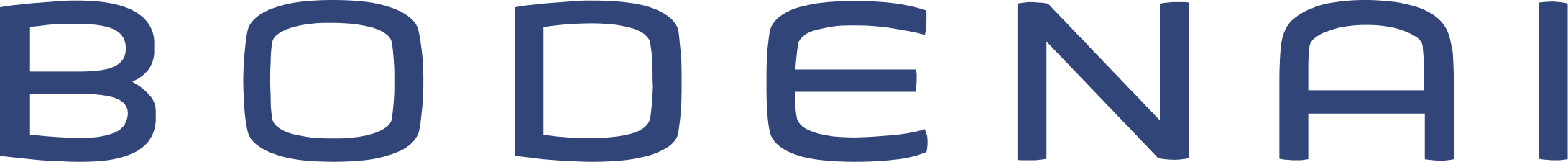}\hspace{1.5mm}\plainlogo{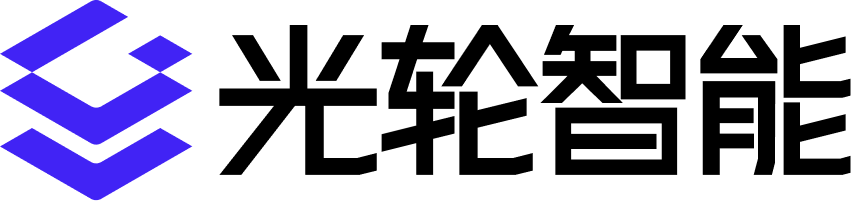}\hspace{1.5mm}\plainlogo{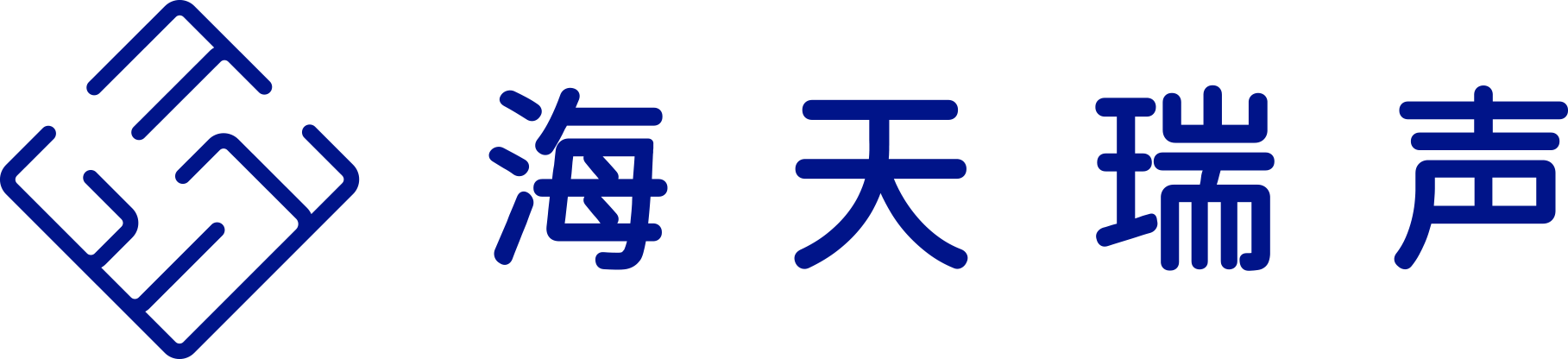}\hspace{1.5mm}\plainlogo{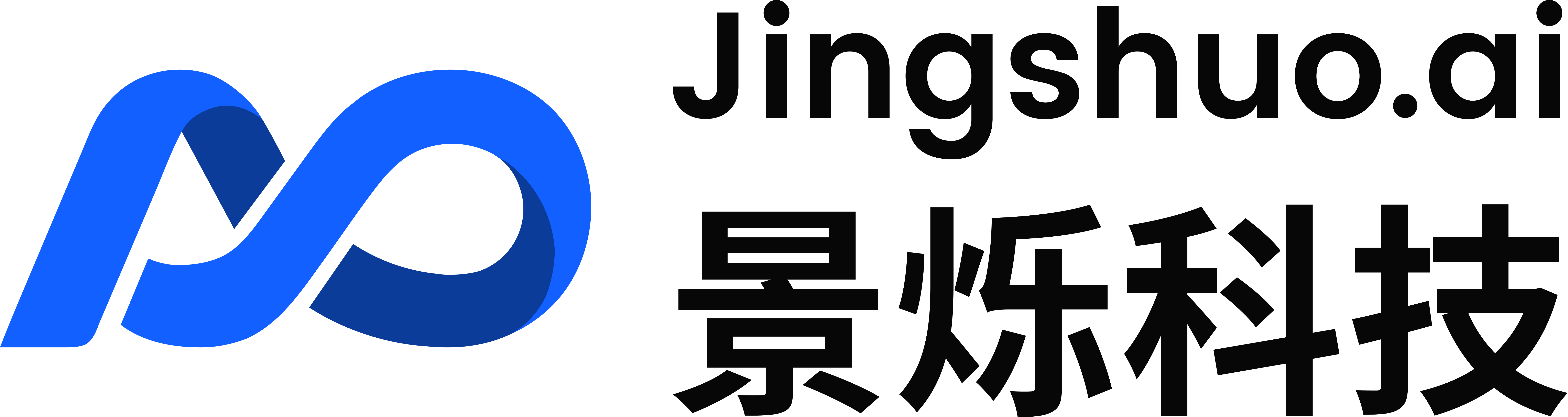}\\[1mm]
    \plainlogo{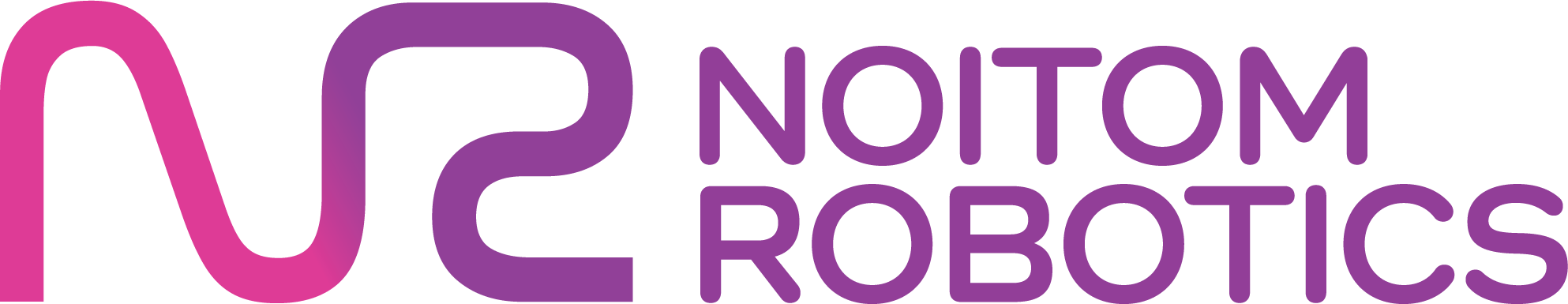}\hspace{1.5mm}\plainlogo{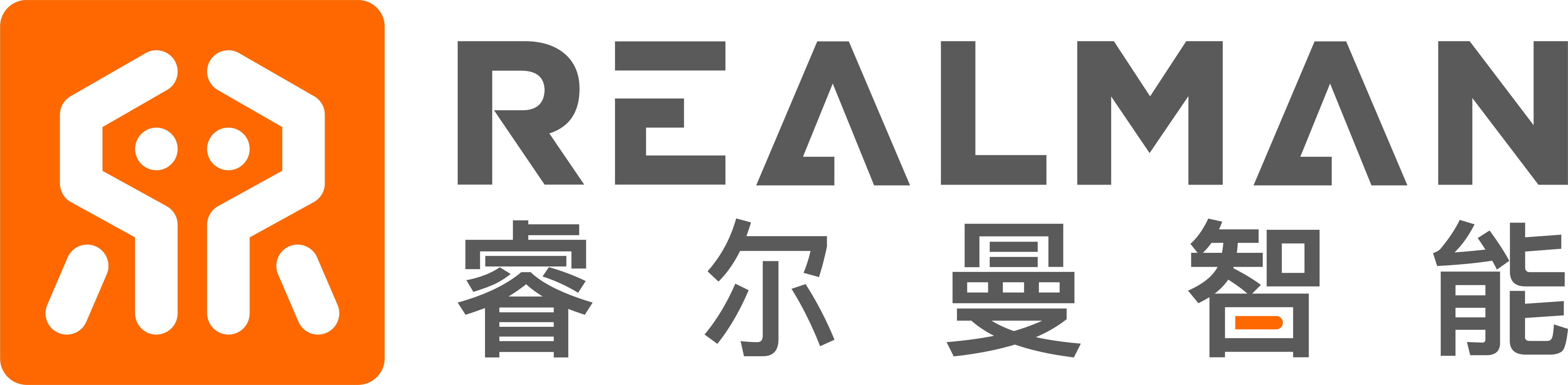}\hspace{1.5mm}\plainlogo{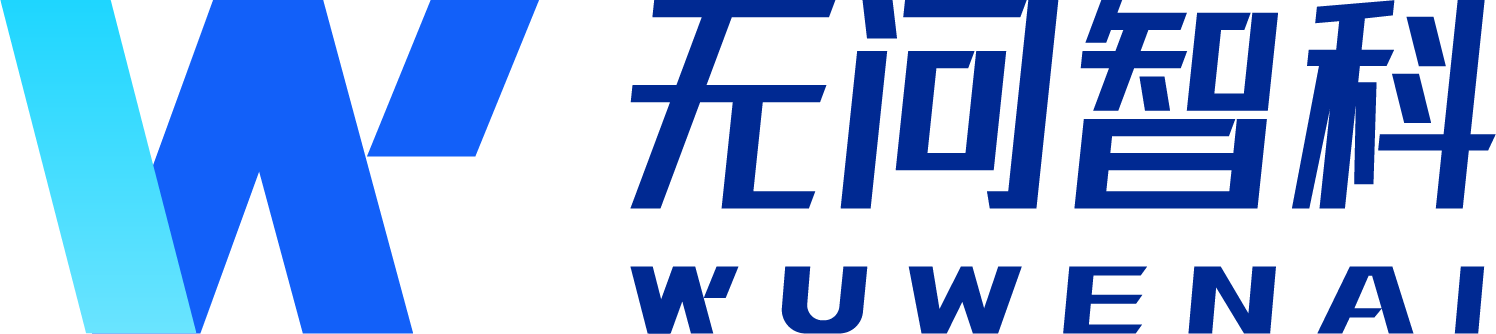}\hspace{1.5mm}\plainlogo{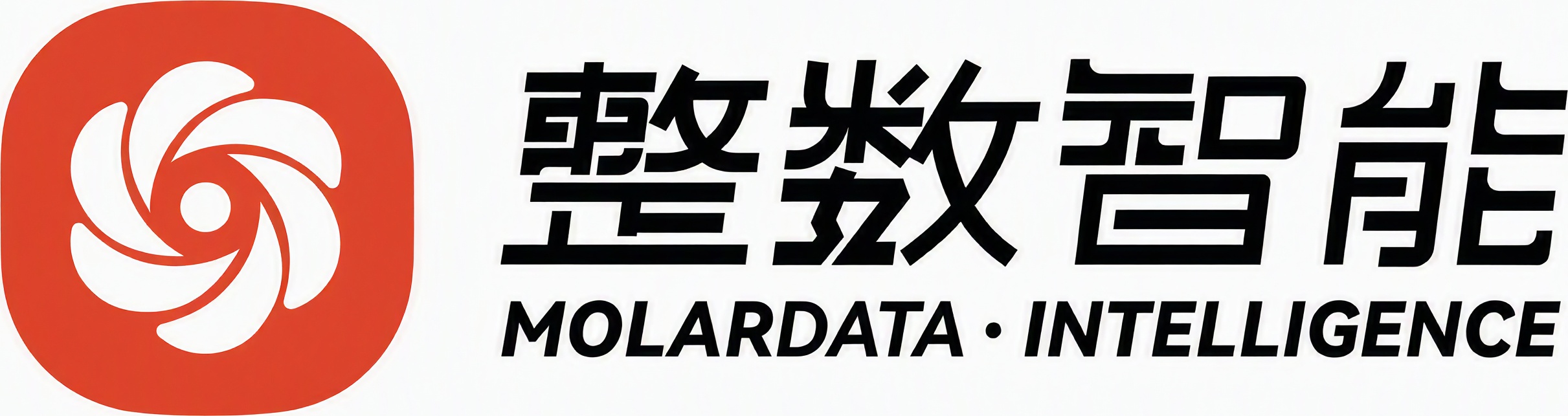}\end{tabular}\\[1mm]
    \logogroupcaption{Organizers} & & \logogroupcaption{Academic Partners} & & \logogroupcaption{Industry Partners}\\
  \end{tabular}
  \par\vskip 2mm
  {\color{black!35}\hrule height 0.4pt}%
}
\checkdata[Technical Report]{December 20, 2026}
\abstract{

As embodied intelligence cycles through new model architectures and training paradigms, 
one question remains fundamental: what makes embodied data effective? 
We present RoboFlywheel, an open, reproducible, and continuously evolving data-centric foundation for embodied AI research. 
It aggregates over 156,500 hours of multi-source embodied data, including 11,179.94 hours of exclusive data contributed by eight leading industry partners,
and characterizes its diversity across embodiments, tasks, scenes, skills, and collection modalities.
A modular processing framework standardizes action representations, cleans trajectories, attaches semantic annotations, 
scores quality, and composes filtering and mixing policies under a "govern once, mix many" principle, 
complemented by large-scale simulation assets and cross-engine infrastructure for controllable data generation. 
To turn data decisions into measurable outcomes, we pair this corpus with a proxy-model evaluation pipeline built on a 4B vision-language-action policy, 
trained under a unified protocol and evaluated on simulation benchmarks. 
Systematic ablations across scale, quality, diversity, processing, and mixing show complementary gains, 
and the end-to-end pipeline composes these data choices into a competitive proxy policy. 
By releasing the data, tooling, experiments, and findings, 
RoboFlywheel shifts embodied data work from ad-hoc craft toward cumulative empirical science.}
\patchcmd{\mymaketitle}{\authorlist}{}{}{}
\patchcmd{\mymaketitle}{\@bottomtitlebar}{}{}{}
\patchcmd{\mymaketitle}{\titlelist\par}{\titlelist\par\vskip 2mm\authorlist\par}{}{}
\patchcmd{\mymaketitle}{\vskip 6mm}{\vskip 3.5mm}{}{}
\patchcmd{\mymaketitle}{\vskip 6mm}{\vskip 3.5mm}{}{}
\patchcmd{\mymaketitle}{\vskip 3mm}{\vskip 1.5mm}{}{}
\patchcmd{\mymaketitle}{\vskip 3mm}{\vskip 1.5mm}{}{}
\patchcmd{\mymaketitle}{\vskip 3mm}{\vskip 1.5mm}{}{}
\patchcmd{\maketitle}{\vskip 6mm}{\vskip 4mm}{}{}
\begin{document}
\maketitle
\enlargethispage{13pt}
\fontsize{10}{12.8}\selectfont
\ifrfwlive
  \markdownInput[rawAttribute=true,texMathDollars=true]{sections/01.md}
\else
\section{Introduction}\par
{}\label{sec:introduction}\unskip{}\par
{}Embodied intelligence is advancing through rapidly shifting technical paradigms. Policy architectures have moved from task-specific visuomotor networks to generalist vision-language-action (VLA) models~\citep{kim2024openvla,black2026pi0visionlanguageactionflowmodel,intelligence2025pi05visionlanguageactionmodelopenworld,lin2025evo,zheng2026x,chen2025internvla,lin2026evodepth,wang2026afford,zhong2026evo}\unskip{} that predict robot actions from visual observations and language instructions, and pretraining on diverse demonstrations has become a standard route to transfer across robots and tasks, as demonstrated by Octo~\citep{team2024octo}\unskip{}, Open X-Embodiment~\citep{o2024open}\unskip{}, and DROID~\citep{khazatsky2024droid}\unskip{}. Amid these shifts, one research question remains both foundational and enduring: \textbf{what makes good embodied data?} How data should be collected, standardized, cleaned, annotated, filtered, and mixed determines what any model can learn, yet the answer today rests largely on scattered experience rather than systematic evidence.\par
{}Current practice exposes three gaps. First, data preparation is rarely reproducible. When a paper only sketches its cleaning and filtering strategy, readers cannot recover the exact operators, their execution order, the filtering thresholds, or the sampling weights assigned to each source; even released code often requires adapting to incompatible interfaces. Second, heterogeneous sources encode inconsistent supervision. Two datasets can use the same units and coordinate frame yet assign different action targets to the same physical motion: one recording system tracks the flange where the gripper attaches to the arm, another tracks the grasp center between the fingers. Across 800 action windows from DROID, the displacement targets computed from the two reference points differ by a median of 2.26 cm and reach 8.68 cm at the 95th percentile. Both labels are physically valid, but training requires a consistent choice. Third, conclusions about data are sensitive to how they are measured. A filtering rule that improves success on static tasks can reduce success when the environment changes during execution, so the evaluation condition itself can reverse which training set appears better.\par
{}\begin{figure}[t]\centering\includegraphics[width=\linewidth]{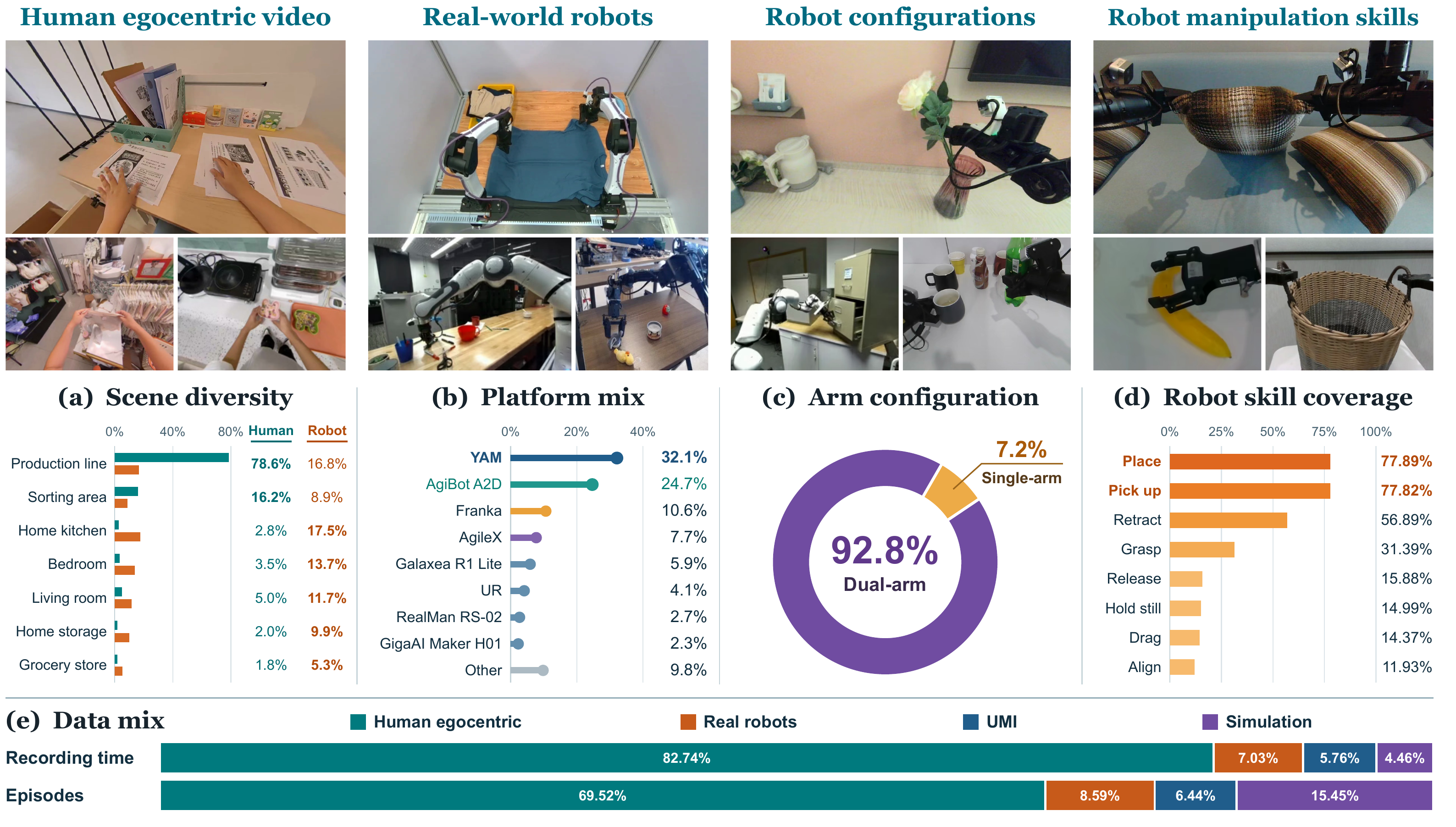}\caption{\textbf{Diversity in RoboFlywheel.} (a) Each bar shows the share of scene-labeled recording time in a given scene, calculated separately for human and robot demonstrations. (b, c) The charts show how real-robot recording time is distributed across platforms and arm configurations. (d) Each bar shows the share of skill-labeled robot episodes containing that skill. Episodes may have multiple scene and skill labels. (e) The stacked bars compare the distribution of recording time and episode counts across data types.}\label{fig:diversity}\end{figure}\unskip{}\par
{}We present \textbf{RoboFlywheel}, an open, reproducible, and continuously evolving research infrastructure for embodied data, organized as the RoboFlywheel Foundation with four components.\par
{}\textbf{RoboFlywheel-Dataset} (Section~\ref{sec:dataset}\unskip{}) aggregates more than 156,500 hours of multi-source heterogeneous demonstrations collected jointly with eight leading embodied-data vendors, together with large-scale simulation streams and first-person human video. We systematically characterize the collection along embodiments, tasks, scenes, skills, and acquisition modalities, and analyze the distributional characteristics that matter for training (Figure~\ref{fig:diversity}\unskip{}).\par
{}\textbf{RoboFlywheel-Recipe} (Section~\ref{sec:recipe}\unskip{}) provides a unified, modular data processing framework covering data standardization, trajectory processing, semantic annotation, quality assessment, filtering, and mixture composition. Declarative recipes and a shared catalog of governance results make every training selection reproducible and iterable under the principle of \emph{govern once, mix many}.\par
{}\textbf{RoboFlywheel-Sim} (Section~\ref{sec:sim}\unskip{}) builds on large-scale simulation assets~\citep{lyu2026rfw,weng2026rfw,guo2026rfw}\unskip{} and cross-engine simulation infrastructure to offer controllable, scalable data construction, and explores the complementary relationship between real and simulated demonstrations.\par
{}\textbf{Proxy Model-Based Evaluation} (Section~\ref{sec:evaluation}\unskip{}) uses a 4B VLA model as a proxy, combined with a unified training protocol and simulation benchmarks, to form a standardized, reproducible pipeline for validating data effectiveness. Returning to the core question, we conduct systematic ablations over data scale, quality, diversity, processing, and mixing ratios, and distill regularities for constructing and using embodied data. An end-to-end experiment further validates the full pipeline, showing that the accumulated data choices compose into a competitive proxy policy rather than only isolated gains.\par
{}Model architectures and technical paradigms will keep iterating, but understanding of data should accumulate. Through open data, tools, experiments, and research findings, RoboFlywheel aims to move embodied data research from experience-driven practice toward systematic empirical study, so that knowledge about embodied data becomes a public asset that the whole community continues to build and refine across paradigm shifts (Section~\ref{sec:discussion}\unskip{}).

\fi
\ifrfwlive
  \markdownInput[rawAttribute=true,texMathDollars=true]{sections/02.md}
\else
\section{RoboFlywheel-Dataset}\par
{}\label{sec:dataset}\unskip{}\par
{}\par
{}RoboFlywheel-Dataset brings together real-robot demonstrations, first-person human video, UMI recordings~\citep{umi}\unskip{}, and simulation data in partnership with eight embodied-data vendors. Figure~\ref{fig:diversity}\unskip{} summarizes the recordings before filtering or mixing. Its 878 subsets from 33 sources contain 11,220,408 episodes spanning 156,551.00 hours, including 129,528.49 hours of human video and 11,013.11 hours of real-robot demonstrations. We examine how embodiment, task, scene, skill, and collection modality affect what a policy can learn from this collection.\par
{}
\subsection{Sources and Collection Partnerships}\par
{}The robot pretraining experiments draw on 13 real-robot teleoperation sources, 14 egocentric human video sources, and 4 simulated sources. The real-robot sources are contributed jointly with our eight data-vendor partners, each operating its own hardware fleet, scene inventory, and collection protocol; the simulated sources include the Franka subset of InternData-M1~\citep{chen2025internvla}\unskip{}. Table~\ref{tab:dataset-sources}\unskip{} summarizes recording time across the full collection before filtering.\par
{}\begin{table}[H]
\centering\captionsetup{skip=4pt}
\caption{Recording time by modality in RoboFlywheel-Dataset before filtering and mixing (Figure~\ref{fig:diversity}e).}
\label{tab:dataset-sources}
\fontsize{8.7}{10.6}\selectfont
\setlength{\tabcolsep}{3pt}
\renewcommand{\arraystretch}{1.09}
\begin{tabular*}{\linewidth}{@{\extracolsep{\fill}}lllr@{}}
\toprule
Source & Modality & Embodiment & Hours \\
\midrule
Human (44 subsets)~\citep{buildaiegocentric100k2025,lightwheel2026egosuite,wang2026egovid,grauman2022ego4d,hoque2026egodexlearningdexterousmanipulation,punamiya2026egoverse,perrett2025hd,genrobot2025genegodata} & Ego video & Human hands & 129,528.49 \\
Real robot (680 subsets)~\citep{abc2026,world2025agibot,wu2025robocoin,khazatsky2024droid,jiang2025galaxeaopenworlddatasetg0,agibotworld2026,walke2023bridgedata,fang2026molmoact2,hou2025robomind,wu2024robomind} & Physical robot & Single- and dual-arm & 11,013.11 \\
UMI (32 subsets)~\citep{genrobot2025realomni,liu2025fastumi} & Handheld & Gripper & 9,020.77 \\
Simulation (122 subsets)~\citep{chen2025internvla,deshpande2026molmob0t,tian2026interndata,mandlekar2023mimicgen} & Simulation & Simulated robots & 6,988.63 \\
\midrule
Total (878 subsets) & 33 sources & Mixed & 156,551.00 \\
\bottomrule
\end{tabular*}
\end{table}
\unskip{}\par
{}Even when operators perform the same task, camera placement, calibration procedures, and task instructions can vary across collection sites. We record these differences during intake and apply a common set of checks to each delivery. Across the full collection in Table~\ref{tab:dataset-sources}\unskip{}, our eight industry partners contributed a total of 11,179.94 hours of first-person human video and real-robot demonstrations before filtering.\par
{}
 
\subsection{Embodiment Diversity}\par
{}The collection covers a spectrum of manipulation embodiments. Arms range from seven-joint Franka Panda platforms to six-joint desktop manipulators such as the WX250s; grippers include the Robotiq 2F-85 and vendor-specific parallel jaws. A seven-joint Panda and a six-joint WX250s can bring their grippers to the same target pose, yet their joint vectors have no direct correspondence, which motivates the end-effector-centric representation described in Section~\ref{sec:recipe}\unskip{}. Under the shared interface, each arm contributes an eight-dimensional state and action—Cartesian position, a unit quaternion, and gripper closure—and bimanual sources concatenate the two arms in a fixed order, yielding a 16-dimensional supervision interface across the collection.\par
{}Two platforms account for 56.8\%{} of real-robot recording time, with YAM contributing 32.1\%{} and AgiBot A2D 24.7\%{}. Dual-arm systems account for 92.8\%{} of the hours (Figure~\ref{fig:diversity}\unskip{}b,c). We classify each recording by the number of arms on the platform, even when only one arm moves. This imbalance motivates separate quotas for single-arm and bimanual demonstrations in the mixing experiments (Section~\ref{sec:evaluation}\unskip{}).\par
{}
 
\subsection{Task and Scene Diversity}\par
{}Real-robot deliveries cover tabletop manipulation, articulated-object interaction such as opening doors and cabinets, and multi-stage household and industrial tasks composed from these primitives.  Human video adds everyday activities performed in natural environments that no robot fleet currently reproduces at comparable scale.\par
{}Scene coverage differs across modalities (Figure~\ref{fig:diversity}\unskip{}a). Living rooms account for 5.0\%{} of scene-labeled human video and 11.7\%{} of scene-labeled robot recordings. Home kitchens show the same pattern, accounting for 2.8\%{} and 17.5\%{}, respectively.
{}A collection that covers many scenes but few within-task variations can still leave a policy brittle under such interventions; Section~\ref{sec:evaluation}\unskip{} examines this distinction quantitatively.\par
{}\par
{}\par
{}The tasks in our partners' recordings vary both within and across scenes (Figure~\ref{fig:task-diversity}\unskip{}). In a kitchen, wiping a stovetop requires maintaining contact with the surface, while putting away plates requires aligning each plate with a slot in the rack. Garment handling spans folding clothes for display, guiding fabric under a sewing machine needle, and hanging clothes in a wardrobe. Other tasks include matching shoes on a conveyor line and restocking a retail display.\par
{}\begin{figure}[H]\centering\includegraphics[width=\linewidth]{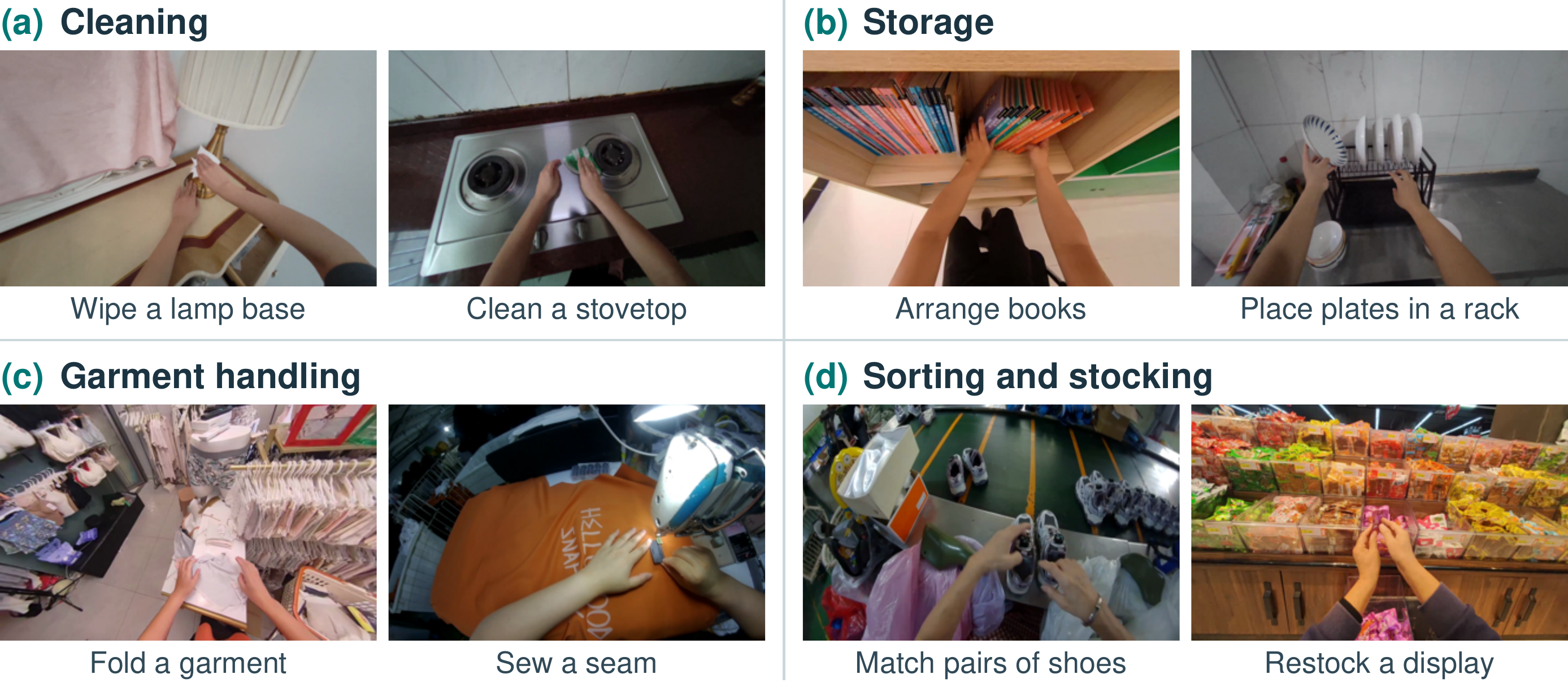}\caption{\textbf{Representative tasks in partner-contributed recordings.} Each pair shows distinct tasks from separate first-person videos.}\label{fig:task-diversity}\end{figure}\unskip{}\par
{}
 
\subsection{Skill Coverage and Semantic Structure}\par
{}A single task can involve several skills. Of the 963,887 real-robot episodes, 204,525 (21.2\%{}) have skill labels. Within this labeled subset, 77.82\%{} include picking up an object, 77.89\%{} include placing one, and 56.89\%{} include retracting the arm (Figure~\ref{fig:diversity}\unskip{}d). Semantic structure is captured through subtask annotation. For DROID~\citep{khazatsky2024droid}\unskip{}, 61,995 demonstrations carrying full-task instructions have been segmented into 122,703 subtask-labeled segments, so the same recordings support both goal-level and stage-level supervision. The unified annotation format in RoboFlywheel-Recipe allows multiple annotations of different granularity to coexist for one episode, which makes skill coverage measurable rather than implicit.\par
{}Skill-level analysis also exposes what filtering can remove. On challenging tasks, the informative demonstrations are often those covering approach, contact, retries, and recovery~\citep{black2026pi0visionlanguageactionflowmodel,ye2025robofac,lin2026fastharness}\unskip{}; a quality filter tuned only on smoothness can preferentially discard them. We therefore report skill and phase coverage before and after filtering, and Section~\ref{sec:evaluation}\unskip{} connects these shifts to downstream success on harder task groups.\par
{}
 
\subsection{Collection Modalities}\par
{}The four acquisition modalities differ in what they supervise. Real teleoperation provides paired visual observations, proprioceptive states, and control targets on physical hardware, at the cost of throughput and scene variety. Simulation provides exact states and actions at scale with controllable variation, but its contact dynamics and rendering differ from the physical world. First-person human video provides rich visual evidence of manipulation in natural scenes yet lacks robot states and action labels entirely; RoboFlywheel uses tracked scene-point motion as a shared supervision signal so that human video can be co-pretrained with robot data (Section~\ref{sec:evaluation}\unskip{}).\par
{}Recording conventions vary accordingly. Robot streams are ingested at their native frame rates—15 FPS for DROID and 30 FPS for the InternData-M1 Franka subset—and human video is processed at 15 FPS. Camera configurations include external third-person views, wrist-mounted views, and depth streams; each view is classified by role and sensor type during intake. These conventions are preserved rather than silently resampled, because frame rate, view role, and the distinction between commanded and measured motion all affect how quality checks and training targets should be interpreted.\par
{}
 
\subsection{Distribution Characteristics and Implications for Training}\par
{}Several distributional properties of the collection directly shape training decisions. Sources differ by orders of magnitude in size, so uniform sampling would let a few large streams dominate; per-source weights and quotas are therefore first-class recipe parameters. Action ranges and recording precision vary across embodiments, so normalization statistics are computed per training set rather than shared globally. Episode lengths are heavy-tailed, and the share of episodes that survive quality filtering differs sharply by source and modality: filtering retains 78.08\%{} of DROID trajectories but only 40.45\%{} of the InternData-M1 Franka subset, and 14.57\%{} of EgoDex~\citep{hoque2026egodexlearningdexterousmanipulation}\unskip{} episodes. Under a fixed update budget, these retention rates change how often each retained example is reused, which Section~\ref{sec:evaluation}\unskip{} shows can matter as much as selection itself.\par
{}These observations motivate the design requirement that dataset analysis, governance, and mixing stay coupled: distributional statistics are computed once during governance, published alongside the data, and reused whenever a new mixture is composed.

\fi
\begingroup
\setlength{\intextsep}{7pt plus 1pt minus 1pt}
\ifrfwlive
  \markdownInput[rawAttribute=true,texMathDollars=true]{sections/03.md}
\else
\section{RoboFlywheel-Recipe}\par
{}\label{sec:recipe}\unskip{}\par
{}When two training mixtures yield different policies, the selected recordings alone cannot show whether the difference arose from action alignment, episode selection, or sampling frequency. RoboFlywheel-Recipe records these decisions separately so researchers can vary one at a time (Figure~\ref{fig:recipe-architecture}\unskip{}). In recursive self-improvement (RSI), coding agents help researchers use policy failures to identify gaps in the data and verify the next mixture (Section~\ref{subsec:rsi}\unskip{}).\par
{}\begin{figure}[H]\centering\includegraphics[width=\linewidth]{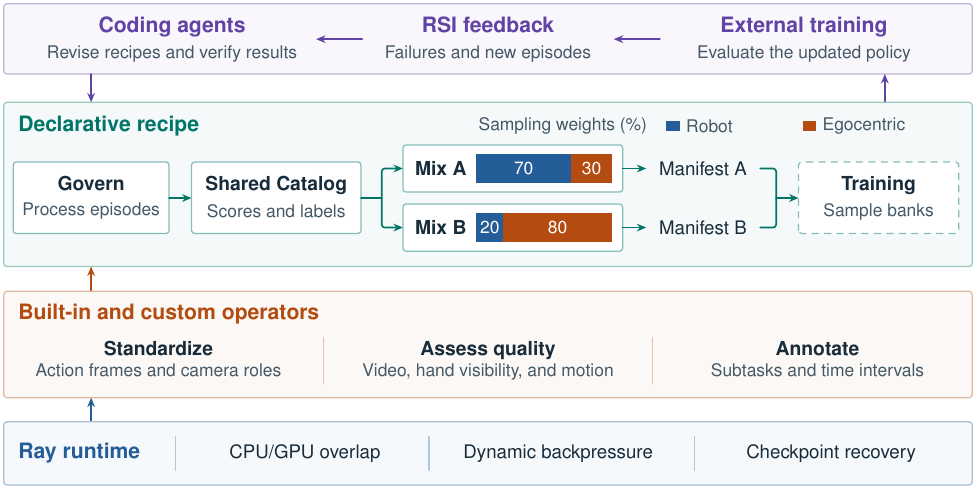}\caption{\textbf{RoboFlywheel-Recipe architecture.} Govern publishes episode measurements to a shared Catalog. Mix A and Mix B select the same episodes with different source weights. The dashed box marks optional sample preparation. Policy evaluation guides the next recipe revision.}\label{fig:recipe-architecture}\end{figure}\unskip{}\par
{}
\subsection{Design Principles and Framework Overview}\par
{}\textbf{Govern once, mix many.} We assess each \emph{episode}, a recording of one interaction, independently of the rules that select it for training. For example, we store the fraction of sampled frames in which the detector finds a hand. Researchers can then lower the visibility threshold and identify additional eligible episodes without running the detector again.\par
{}\textbf{Modular execution.} A declarative YAML recipe specifies data sources, operators, and selection rules. Researchers can run the modules together or separately. \emph{Govern} aligns recordings and publishes per-episode scores, annotations, and eligibility decisions to a \emph{Catalog}. \emph{Mix} queries one or more Catalogs and writes the selected episodes to a manifest. The optional \emph{Training} module binds fields and camera views and builds a sample bank for each source.\par
{}\textbf{Reproducibility and traceability.} Each module records its inputs and outputs in a receipt. Following these receipts from a training sample back to its source recording reveals which measurements and selection rules determined its inclusion. Researchers can replay the selection against the same Catalogs using the original rules and seed.\par
{}
 
\subsection{Unified Data Representation and Alignment}\par
{}\label{subsec:standardization}\unskip{}\par
{}Two robots can grasp the same cup with different joint configurations. Even when both report Cartesian poses, their position labels depend on which point on the gripper they track. Figure~\ref{fig:alignment-overview}\unskip{} shows how these and other recording conventions affect the labels used for training.\par
{}
\begin{figure}[H]
\centering
\includegraphics[width=\linewidth]{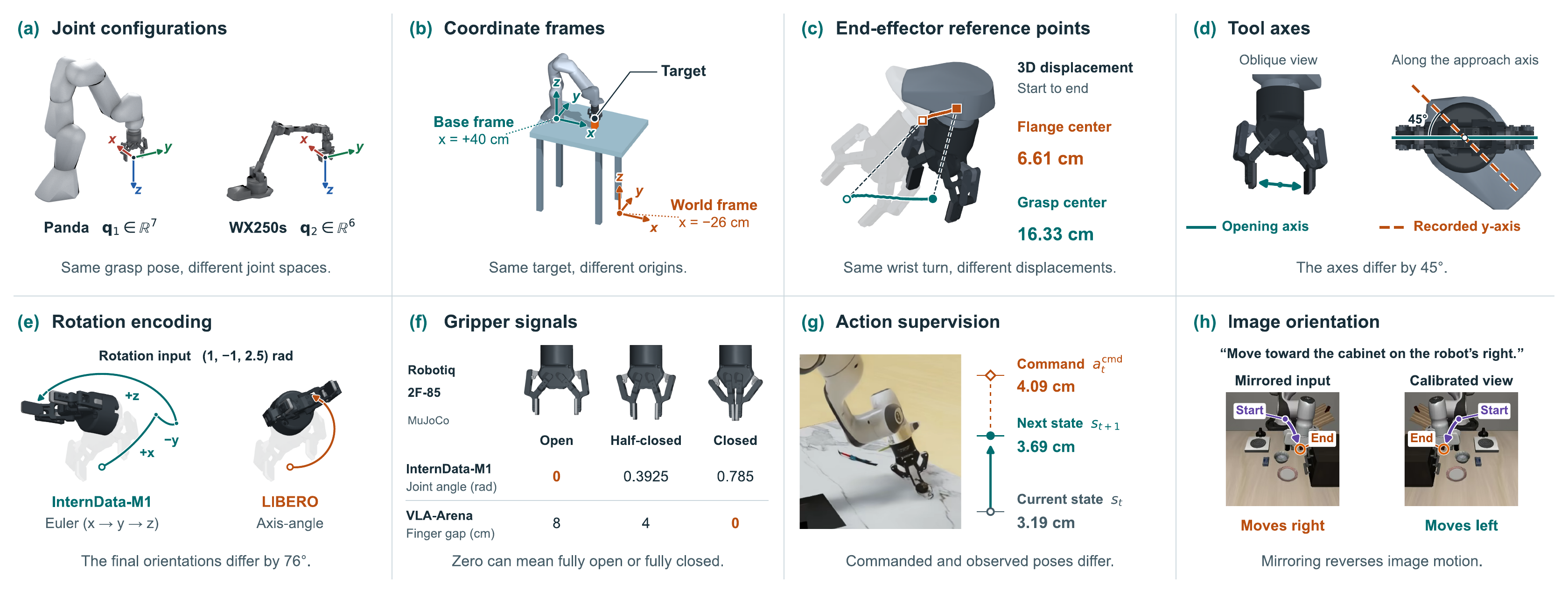}
\caption{\textbf{Sources of misalignment in robot demonstrations.}
(a) Different joint configurations yield the same grasp pose.
(b--d) The coordinate frame, reference point, and tool axes determine the recorded pose.
(e,f) Identical numbers can encode different rotations or gripper openings.
(g) A commanded pose can differ from the next observed pose.
(h) Mirroring reverses the apparent direction of motion from start to end.}
\label{fig:alignment-overview}
\end{figure}
\unskip{}\par
{}\textbf{Episode schema.} The schema distinguishes joint configurations, end-effector poses, and gripper signals for each arm. It records whether poses are absolute or relative, retains camera roles and available calibration, and links instructions and subtask labels to the original frame intervals. We describe alignment for the parallel grippers used in our transfer experiments.\par
{}\textbf{Geometric alignment.} We recover flange poses from joint angles by forward kinematics or transform recorded Cartesian poses into the robot base frame (\ensuremath{x} forward, \ensuremath{y} left, \ensuremath{z} up). We decode each source's rotation convention because the same three values can specify different orientations when interpreted as Euler angles or as a rotation vector (Figure~\ref{fig:alignment-overview}\unskip{}e).\par
{}We define the tool center point (TCP) as the midpoint between the finger pads. A wrist rotation can change the direction of the flange-to-TCP offset in the base frame, so subtracting the starting position need not cancel the offset (Figure~\ref{fig:alignment-overview}\unskip{}c). We therefore transform flange poses to TCP poses before computing displacements. The tool frame's \ensuremath{z}-axis follows the approach direction and its \ensuremath{y}-axis follows the opening direction.\par
{}Across 800 windows of 50 steps from 100 DROID demonstrations, we compared flange and TCP displacements relative to the start of each window. After excluding 4,836 repeated padding targets, the Euclidean distance between the displacement vectors had a median of 2.26 cm and a 95th percentile of 8.68 cm. This comparison isolates the reference point. Section~\ref{subsec:processing}\unskip{} evaluates the full alignment pipeline.\par
{}\textbf{State and action targets.} Each arm's observed state and absolute target use eight values (Figure~\ref{fig:alignment-pipeline}\unskip{}). Three give the TCP position in meters, four encode orientation as a scalar-first unit quaternion \ensuremath{(w,x,y,z)}, and one gives gripper closure from 0 (open) to 1 (closed). We choose quaternion signs for temporal continuity and calibrate closure separately for commands and feedback.\par
{}
\begin{figure}[H]
\centering
\includegraphics[width=\linewidth]{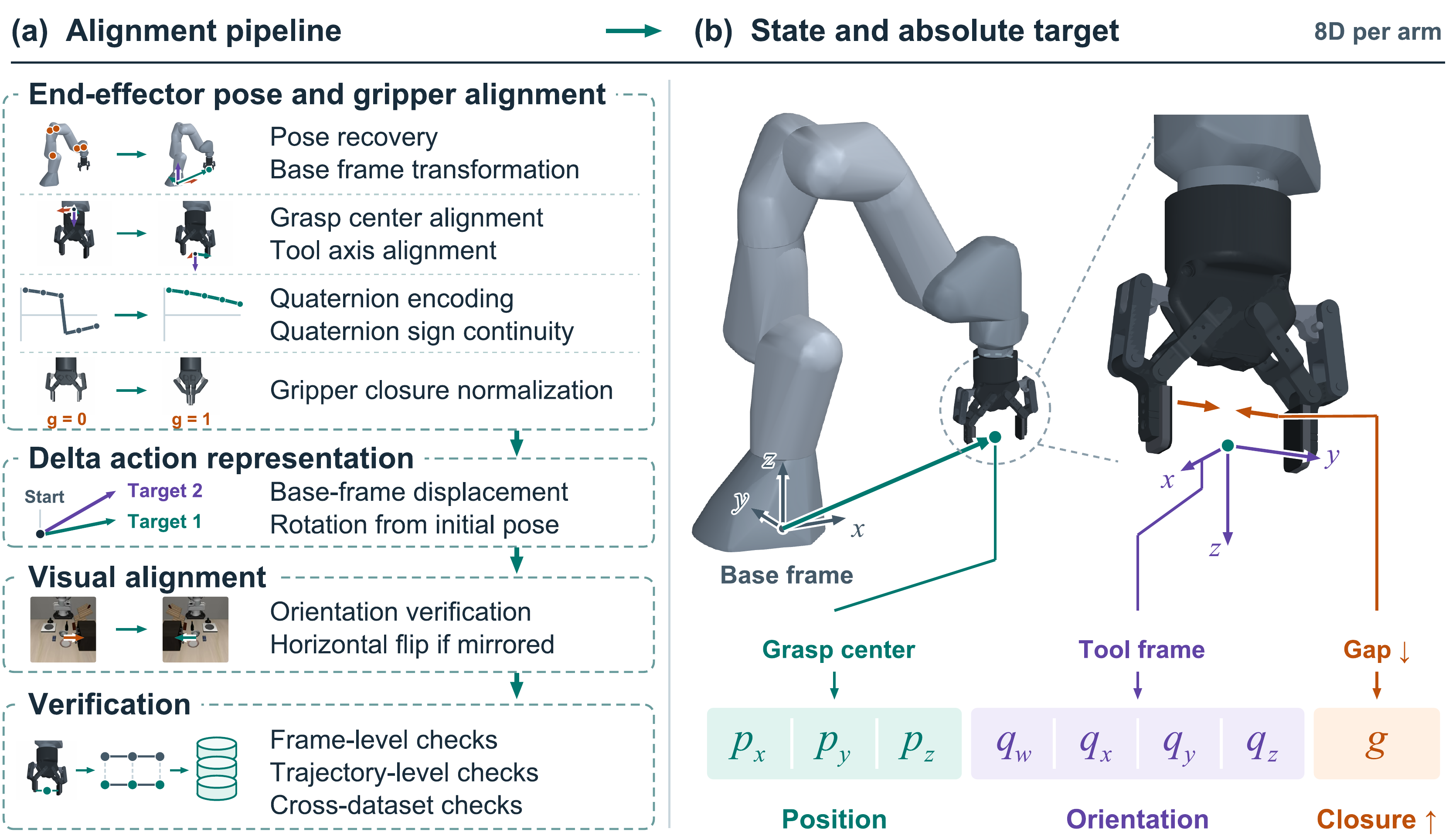}
\caption{\textbf{From source records to a common action representation.}
(a) We align poses and gripper signals before computing relative actions, then check the camera views and verify the alignment.
(b) Each arm's state and absolute target encode the position of the grasp center (TCP), the orientation of the tool frame, and gripper closure. Closure increases as the finger gap narrows.}
\label{fig:alignment-pipeline}
\end{figure}
\unskip{}\par
{}All relative targets in a window share the initial observed pose. We express translation in the robot base frame and rotation relative to the initial tool frame. Gripper closure remains absolute. If a demonstration pairs a later observed pose with an explicit gripper command, we preserve both the pose's time offset and the command.\par
{}\textbf{Verification against the recording.} A cup can hold the fingers apart even when the controller requests full closure. We compare measured closure with the visible finger gap while preserving the command as the target when available.\par
{}In calibrated views, we compare the projected TCP with the visible midpoint between the fingers. We correct a mirrored view only when reflection aligns them on both sides of the image. The robot-relative action and instruction remain unchanged (Figure~\ref{fig:alignment-overview}\unskip{}h).\par
{}
 
\subsection{Data Quality Assessment and Semantic Annotation}\par
{}A sharp egocentric video may show little manipulation, and a pause in a robot trajectory may indicate that the gripper is holding an object steady. We use four groups of quality operators and a separate group of semantic annotation operators. Each recipe specifies which scores determine eligibility and which flags call for review. A missing measurement remains distinct from a passing score.\par
{}We assess whether objects and contacts are visible (Figure~\ref{fig:quality-examples}\unskip{}a–c) and whether the video preserves the timing of motion (d–f). The egocentric examples (g–i) show limited hand visibility, a black frame as a specific case of corruption, and large camera motion. The trajectory checks (j–l) assess the reliability of action targets. These nine checks provide a set of quality assessment operators that can be selectively applied according to the characteristics of each dataset.\par
{}
\begin{figure}[H]
\centering
\includegraphics[width=\linewidth]{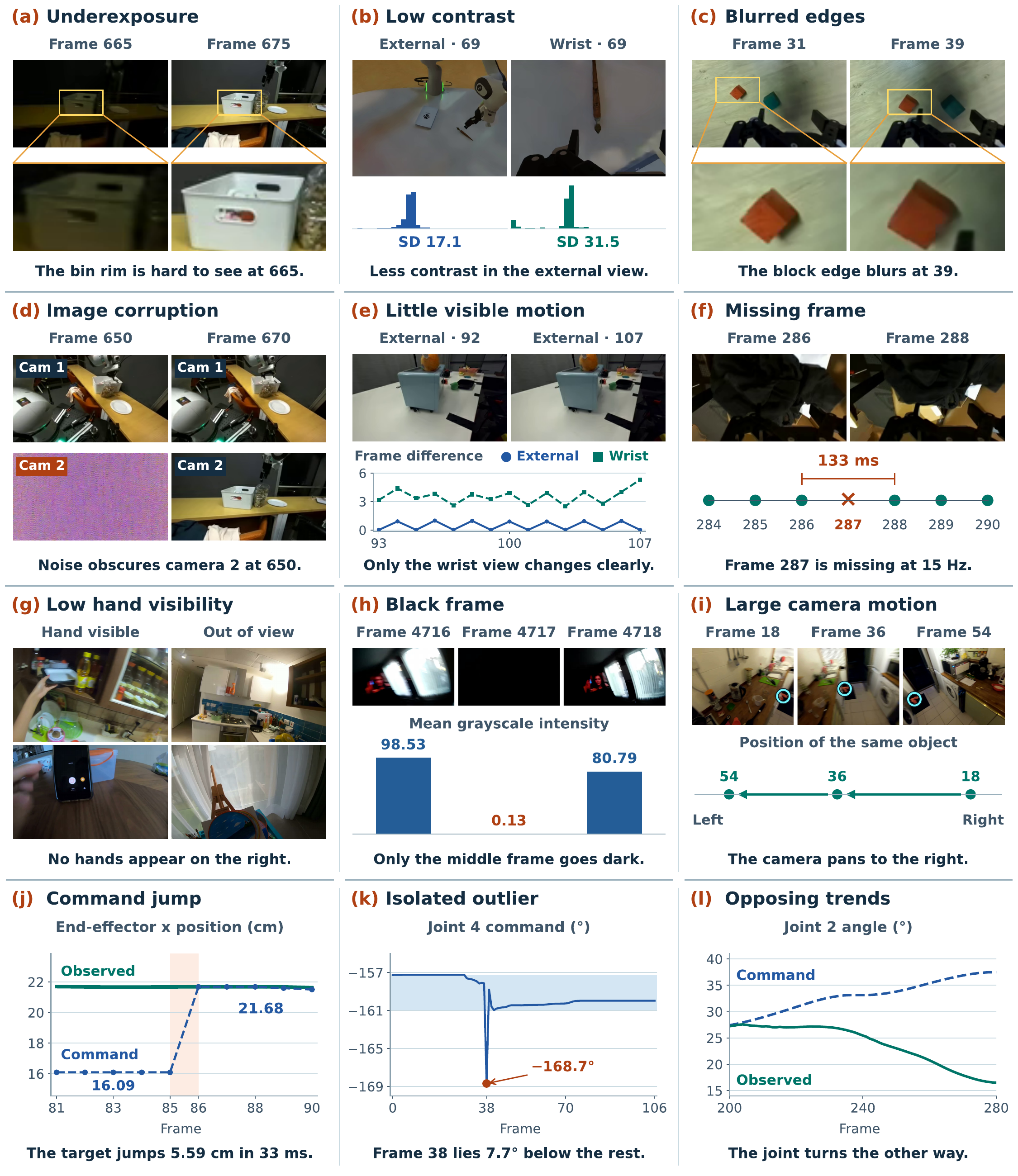}
\caption{\textbf{Image, video, and trajectory quality checks.}
(a--c) Insets magnify the bin rim and block edges. SD denotes the standard deviation of grayscale intensities.
(d--f) Corruption affects only one camera in (d). Each point in (e) compares consecutive frames in one view. The gap in (f) spans two frame intervals, indicating one missing observation.
(g--i) We compare hand visibility across clips, show a black frame between its immediate neighbors, and track the circled object across three sampled frames during a camera pan.
(j--l) Dashed lines show commands and solid lines show observations in (j) and (l). Shading in (k) marks the range of the other commands.}
\label{fig:quality-examples}
\end{figure}
\unskip{}\par
{}\textbf{Record integrity and synchronization.} Format checks compare field definitions, task and episode indices, camera roles, frame rates, and resolutions with the source metadata. Within each episode, we check sequence lengths, frame indices, timestamps, and temporal offsets across views to establish which observations can be paired with each action.\par
{}\textbf{Image quality and video continuity.} For each RGB view, we measure exposure in the central workspace, contrast from the spread of grayscale intensities, and sharpness from local intensity differences near edges. A wrist camera may be the only view that captures contact. We therefore retain each view's scores and use the lowest score across views for each image check in the filtering experiments.\par
{}We detect corruption from the spatial structure of a frame and estimate missing frames from gaps in presentation timestamps. To flag a suspected freeze, we look for runs of small differences between consecutive frames. A gripper closing in a small part of an external view may barely change the frame average, even when the wrist view clearly shows motion (Figure~\ref{fig:quality-examples}\unskip{}e). We record the affected view and interval so that the two views can be compared.\par
{}In the ingested Ego4D subset, videos that fail at least one quality check account for 58.43\%{} of the total recording time. Filtering them before pose estimation avoids unnecessary inference.\par
{}\textbf{Hand visibility and camera motion.} For egocentric recordings, we measure the fraction of sampled frames in which the detector finds at least one hand. A clear view of the kitchen can still omit the hands needed to learn a grasp. To estimate camera motion, we track image features at a fixed frame stride~\citep{lucas_kanade}\unskip{} and normalize the median displacement of inliers~\citep{ransac}\unskip{} by the longer image dimension. We report mean motion, the fraction of pairs with reliable estimates, and the fraction of reliable pairs exceeding a motion threshold. Pairs with insufficient texture remain unmeasured.\par
{}\textbf{Robot trajectory quality.} When both joint angles and end-effector poses are available, we compare the recorded poses with forward kinematics. We assess smoothness, path efficiency, terminal stability, gripper consistency, acceleration spikes, and tracking error. We flag static intervals for review.\par
{}The three trajectory checks in Figure~\ref{fig:quality-examples}\unskip{}j–l address different errors. A sudden jump must depart from the local trend and produce a peak in the second or third difference. This helps distinguish a jump from fast, smooth motion. We test extreme values against bounds for each action dimension. To compare motion directions, we first estimate the delay between a command and the observed response, then compare the signs of their changes during active motion. For bimanual demonstrations, we score each arm separately, retain the lower available score per metric, and combine the flagged intervals.\par
{}\textbf{Semantic annotation.} When field descriptions are incomplete, a multimodal model infers field meanings from recorded values, summary statistics, and sample images. We verify these mappings against array shapes and command–observation pairs. Episode tags identify actions, objects, and environments. Trajectory keyframes guide the assignment of subtask instructions to frame intervals. DROID contains 122,703 annotated segments.\par
{}
 
\subsection{Reproducible Data Recipes and Training Mixtures}\par
{}Two recipes can select identical demonstrations yet expose the policy to very different proportions of robot and egocentric data. We control episode retention and source sampling independently.\par
{}\textbf{Reproducible selection.} In the example recipe (\hyperref[app:example-recipe]{Appendix~C}\unskip{}), Mix filters robot demonstrations by trajectory quality and egocentric videos by hand visibility. For each source \ensuremath{s}, Mix ranks the \ensuremath{N_s} qualifying episodes deterministically using dataset and episode identifiers and a selection seed. It retains the first \ensuremath{\lfloor f_s N_s \rfloor} episodes for retention fraction \ensuremath{f_s}. With the Catalog, filters, and seed fixed, increasing \ensuremath{f_s} preserves all previously selected episodes. Replaying the filters distinguishes episodes that failed a check from those that qualified but fell outside the retained fraction.\par
{}\textbf{Controlling training exposure.} Mix A and Mix B retain the same 10\%{} of qualifying robot demonstrations and 50\%{} of qualifying egocentric videos (Figure~\ref{fig:recipe-architecture}\unskip{}). Raising the egocentric sampling weight from 30\%{} to 80\%{} more than doubles the expected number of egocentric draws at a fixed sampling budget. The Mix receipt records the normalized source weights. The training program determines the draw order independently of the selection seed.\par
{}\textbf{Reuse across recipe changes.} Each source's sample bank depends on its selected episodes and their encoding (Figure~\ref{fig:recipe-binding}\unskip{}). A stricter hand visibility threshold can change the egocentric selection while leaving the robot bank intact. Adding a camera view preserves the selection but changes the encoding. In either case, Training rebuilds the affected bank only if no existing bank matches both the selection and the encoding. Changing only the weights reuses both banks.\par
{}\begin{figure}[H]\centering\includegraphics[width=\linewidth]{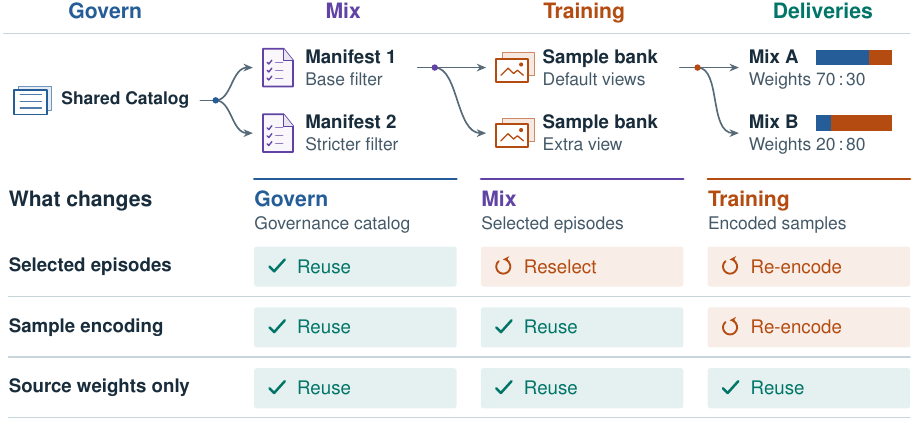}\caption{\textbf{Reuse across recipe changes.} The diagram and table follow one source. Both filters query the same Catalog. Training reuses Manifest 1 when encoding an extra camera view. Mix A and Mix B reuse the same sample bank while changing the relative weights of robot and egocentric data.}\label{fig:recipe-binding}\end{figure}\unskip{}\par
{}
 
\subsection{Scalable and Extensible Data Processing}\par
{}Adding a new robot can require custom calibration and quality checks. Running these checks across millions of episodes also requires coordinating CPU, GPU, and storage resources.\par
{}\textbf{Extending the pipeline.} Govern combines 20+ built-in operators with custom operators registered from individual Python files. Dataset-level operators establish shared calibration or field semantics. Episode-level operators can use earlier results to skip costly work, such as pose estimation on unusable videos. A separate storage interface lets operators run unchanged across backends.\par
{}\textbf{Distributed execution.} The Ray runtime overlaps remote reads, CPU preprocessing, GPU inference, and writes across batches. It limits concurrent reads to control bandwidth use. When results accumulate faster than writers can persist them, dynamic backpressure slows the submission of new batches. In an egocentric video quality and pose extraction run, GPU utilization reached 100\%{} and CPU utilization reached 95.8\%{}.\par
{}\textbf{Recovery after interruption.} On restart, the runtime verifies committed outputs, reschedules unfinished tasks, and checks coverage before publishing the Catalog. In a run spanning 475 datasets and about 10.1 million logical episodes, the runtime reused roughly 5 million committed results. The first new task committed about 17 minutes after restart.\par
{}\textbf{Selection at scale.} Mix queries Catalog columns without opening videos. In a separate local benchmark with about ten million candidates, Mix selected half of each source's episodes with at least 60 frames. Filtering, sampling, manifest publication, and validation took about four minutes for 4.65 million selected episodes. This excludes governance and sample preparation.\par
{}
 
\subsection{Recursive Self-Improvement}\par
{}\label{subsec:rsi}\unskip{}\par
{}A policy that fails to retry a grasp after an object slips may have seen too few successful recoveries. To decide whether to change the recipe or collect more data, researchers need to know which recovery episodes were available, which were selected, and how often they were likely to be sampled (Figure~\ref{fig:recipe-rsi}\unskip{}).\par
{}\textbf{Diagnosing coverage.} A coding agent compares the recovery episodes in the Catalogs and the manifest, checks why episodes were excluded, and inspects the weights of the selected sources. If labels cannot distinguish successful retries from failed attempts, the agent helps implement a task-specific operator and checks it against labeled examples.\par
{}\textbf{Revising the recipe.} If a source contains the desired recoveries but contributes too few training samples, researchers can raise its weight. If a failure scenario is absent from the recordings, researchers collect new demonstrations. The agent runs Govern on the new source and reuses the existing Catalogs.\par
{}\textbf{Verifying the revision.} The agent compares manifests and delivery receipts. A weight change should preserve episode membership. For new data, the agent checks which demonstrations passed the filters and entered the mixture.\par
{}An external training system updates the policy on the verified mixture. Researchers evaluate grasp recovery on held-out tasks and use the results to guide the next revision.\par
{}\begin{figure}[H]\centering\includegraphics[width=\linewidth]{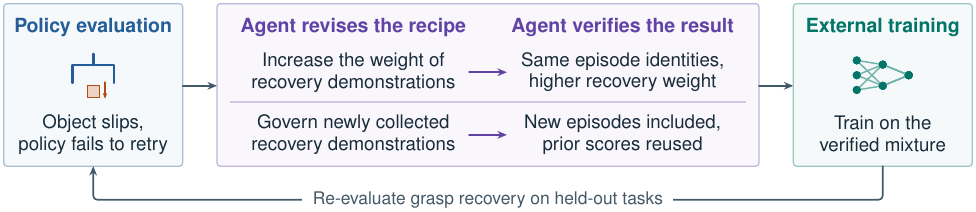}\caption{\textbf{Agent-assisted data governance in an RSI round.} The two paths address infrequent sampling and missing demonstrations, respectively.}\label{fig:recipe-rsi}\end{figure}\unskip{}

\fi
\ifrfwlive
  \markdownInput[rawAttribute=true,texMathDollars=true]{sections/04.md}
\else
\section{RoboFlywheel-Sim}\par
{}\label{sec:sim}\unskip{}\par
{}Real-world teleoperation grounds policy learning in physical observations and control targets, yet scaling it across combinatorial variations in objects, appearance, layout, and task ordering is costly, and repeatable checkpoint comparison on physical fleets is impractical. RoboFlywheel-Sim provides the simulation pillar of RoboFlywheel: a multi-backend infrastructure spanning MuJoCo, Isaac Sim, and Genesis that decouples scene construction, controllable data generation, and closed-loop evaluation from simulator-specific APIs. It constructs reusable, contact-verified simulation assets, supplies more than 1,500 hours of standardized multi-view demonstrations across three embodiments and 77 tasks to RoboFlywheel-Recipe (Section~\ref{sec:recipe}\unskip{}), and complements Section~\ref{subsec:mixing}\unskip{} with task-level real–sim complementarity evidence on physical hardware.\par
{}
\subsection{Cross-Engine Simulation Infrastructure}\par
{}\label{subsec:sim-infra}\unskip{}\par
{}Simulators excel along complementary axes—contact accuracy in MuJoCo~\cite{mujoco}\unskip{}, photorealistic rendering in Isaac Sim~\cite{gao2026nvidia}\unskip{}, and GPU-parallel throughput in Genesis~\cite{genesis}\unskip{}—yet single-backend toolchains~\cite{isaaclab,maniskill3,chen2025robotwin}\unskip{} hinder asset reuse and expose policies to single-simulator visual and dynamical biases. Extending multi-simulator abstraction beyond asset migration and benchmarking~\cite{roboverse}\unskip{}, RoboFlywheel-Sim separates simulator internals from task workflows through a three-tier architecture: Backends, Interfaces, and Workflows (Figure~\ref{fig:sim-architecture}\unskip{}).\par
{}\begin{figure}[H]\centering\includegraphics[width=\linewidth]{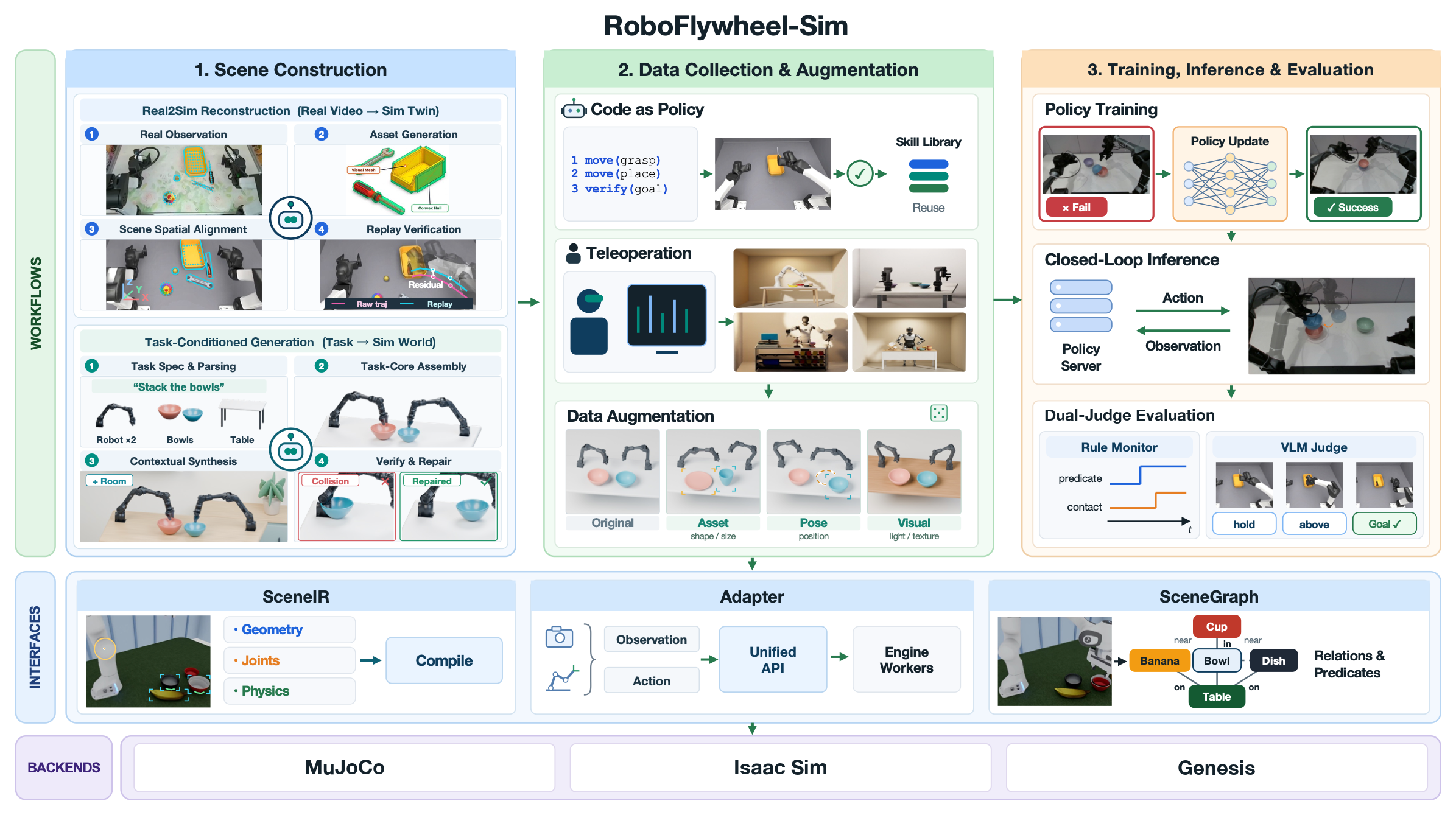}\caption{\textbf{Three-tier architecture of RoboFlywheel-Sim.} Isolated Backends run MuJoCo, Isaac Sim, and Genesis; Interfaces expose SceneIR, Adapter, and SceneGraph as cross-engine contracts; Workflows connect scene construction, controllable data generation, and policy training and closed-loop evaluation into a diagnostic flywheel.}\label{fig:sim-architecture}\end{figure}\unskip{}\par
{}At the base tier, MuJoCo, Isaac Sim, and Genesis run physics stepping and multi-view rendering in isolated environments, supporting single-backend execution or parallel multi-backend collection and evaluation under one task configuration. Above them, three contracts decouple upper-level workflows from simulator APIs. SceneIR specifies embodiments, object geometry, joints, physical parameters, materials, lighting, and cameras in an engine-agnostic representation that target compilers translate to all three backends for single-authoring, multi-backend execution. Adapter provides a uniform runtime entry for task solvers, teleoperation controllers, and external policy servers, standardizing observations, actions, resets, and synchronized recording so identical code and checkpoints run across engines without rewriting. SceneGraph encodes entities and spatial relations (containment, support, proximity, and stage ordering) atop unified state, bounding augmentation to collision-safe, semantically valid configurations downward and supplying engine-agnostic stage and success predicates upward.\par
{}\textbf{Decoupled serving and dual-judge evaluation.} Policies run in isolated compute nodes behind a unified serving interface; at each control step, the simulator pauses physics stepping while awaiting actions and aligns control and camera rates on the simulation clock, eliminating latency distortion across backends. Frozen evaluation bundles execute in parallel across multi-GPU clusters via Ray~\cite{ray}\unskip{}, combining per-step Rule Monitors (poses, contacts, and SceneGraph predicates with multi-frame hold and fail-priority checks) with post-rollout VLM Judges (structured scores, rationales, and evidence frames for semantic criteria). Aggregated failure modes and coverage gaps drive next-round targeted collection and sim–real mixing, closing the simulation half of the recursive self-improvement loop in Section~\ref{subsec:rsi}\unskip{}.\par
{}
 
\subsection{Simulation Assets and Dual-Path Scene Construction}\par
{}\label{subsec:sim-assets}\unskip{}\par
{}Reliable synthetic data depends on assets that are physically faithful under contact and economical to scale. RoboFlywheel-Sim unifies Real2Sim reconstruction~\cite{rialto,urdformer,acdc}\unskip{}, task-conditioned scene generation~\cite{robogen}\unskip{}, and direct USD/MJCF import into identical, sim-ready SceneIR and SceneGraph representations.\par
{}\textbf{Real2Sim reconstruction.} To avoid manual authoring and per-trajectory foundation-model calls, Real2Sim builds contact-verified twins in four stages: capturing multi-view videos, depth, and synchronized joint trajectories; segmenting objects with SAM~2~\cite{sam2}\unskip{} while retrieving shared library assets and generating cavity-preserving convex colliders so hollow receptacles and tight insertions retain accurate contact geometry; solving camera extrinsics and the workspace plane from sensor calibration; and replaying recorded real trajectories under pure contact physics, routing failed replays back for refinement. Sharing robot models, calibrations, and object assets across trajectories eliminates per-trajectory foundation-model calls and yields verified reference trajectories for solver synthesis. Across 12 real-world scenes, this structured pipeline outperforms direct single-pass scene generation from a foundation model—raising PSNR from 8.23 to 14.69 dB, Task-Region PSNR (robot masked out) from 8.70 to 13.96 dB, and SSIM from 0.361 to 0.487—with contact replay verified on real tasks such as Cup Transfer and Screwdriver into Bin.\par
{}\textbf{Task-conditioned scene generation.} To scale beyond recorded workstations, a task-conditioned generator turns natural-language or structured task prompts into interactive worlds across four stages: parsing object categories, constraints, and spatial relations; assembling task-critical objects from large-scale rigid and articulated physical asset libraries; synthesizing surrounding furniture, support surfaces, and room layouts; and verifying collision and stability with bounded layout repair. Together, Real2Sim twins, rigid and articulated asset libraries, and USD/MJCF imports ground the asset inventory in physical contact while supporting broad environment diversity.\par
{}
 
\subsection{Controllable, Scalable Data Construction}\par
{}\label{subsec:sim-data}\unskip{}\par
{}Atop verified SceneIR and SceneGraph scenes, RoboFlywheel-Sim combines three complementary synthesis layers to balance manipulation complexity, physical validity, and multi-engine scale.\par
{}\textbf{Multi-paradigm trajectory generation.} For programmatically decomposable tasks, a coding agent performs iterative Code as Policy~\cite{codeaspolicies}\unskip{} task-program synthesis~\cite{embodiedswe,gensim2}\unskip{} via Adapter, using Real2Sim replay priors when available and incorporating verified manipulation and observation primitives into a reusable skill library. Across 10 tasks on PiperX bimanual (6) and AgiBot G2 humanoid (4) evaluated over three representative models, relative to a baseline without reference replays or a skill library, reference guidance raises five-task completion to 100.0\%{} across all three models (up from 40.0\%{}–60.0\%{} on weaker models) while consistently reducing relative inference overhead; without references across all 10 tasks, reusing the skill library lifts weaker models by +20.0 percentage points (\ensuremath{4/10 \rightarrow 6/10}) while preserving the strong baseline (9/10). For contact-rich or unstructured long-horizon skills, real-time VR, motion-capture, and leader-arm teleoperation attach through the same Adapter with live kinematic retargeting, sharing recording, online segmentation, and export formats.\par
{}\textbf{SceneGraph-constrained augmentation and LeRobot delivery.} To expand distribution coverage without breaking task feasibility, SceneGraph predicates constrain randomization across four axes—asset substitution (shape/size), layout and pose perturbation, visual appearance (background/lighting/texture), and physics dynamics—run in batch across Isaac Sim, MuJoCo, and Genesis with automatic failure filtering. Deployed across Franka Panda, PiperX bimanual, and AgiBot G2 humanoid, RoboFlywheel-Sim spans 77 tasks and more than 1,500 hours of standardized multi-view data (Table~\ref{tab:sim-inventory}\unskip{}), complementing the external simulation sources analyzed in Sections~\ref{sec:dataset} and~\ref{sec:evaluation}\unskip{}. Verified rollouts export in LeRobot~\cite{cadene2026lerobot}\unskip{} format with automated temporal alignment, source-aware splitting, and unit checks, entering RoboFlywheel-Recipe's Govern \ensuremath{\rightarrow} Mix \ensuremath{\rightarrow} Training workflow (Section~\ref{sec:recipe}\unskip{}) under identical governance and mixing rules as physical-robot deliveries.\par
{}\begin{table}[H]
\centering\captionsetup{skip=4pt}
\caption{Multi-engine standardized simulation data produced by RoboFlywheel-Sim. All trajectories are exported in LeRobot format with synchronized multi-view RGB (overhead/head and dual wrists), proprioceptive states, and applied actions across Isaac Sim, MuJoCo, and Genesis.}
\label{tab:sim-inventory}
\fontsize{8.7}{10.6}\selectfont
\setlength{\tabcolsep}{3pt}
\renewcommand{\arraystretch}{1.09}
\begin{tabular*}{\linewidth}{@{\extracolsep{\fill}}lrlr@{}}
\toprule
Robot Embodiment & Tasks & Representative Task Families & Hours \\
\midrule
Franka Panda (single-arm) & 27 & Pick, place, and container loading & $>$500 \\
PiperX (bimanual) & 35 & Bimanual coordination and sorting & $>$500 \\
AgiBot G2 (humanoid) & 15 & Tabletop dual-arm and upper-body manipulation & $>$500 \\
\addlinespace[2pt]
\textbf{Total (3 embodiments $\times$ 3 backends)} & \textbf{77} & \textbf{Multi-engine suite (Isaac Sim, MuJoCo, Genesis)} & \textbf{$>$1,500} \\
\bottomrule
\end{tabular*}
\end{table}
\unskip{}\par
{}
 
\subsection{Real–Sim Complementarity in Closed-Loop Real-Robot Adaptation}\par
{}\label{subsec:sim-complementarity}\unskip{}\par
{}While Section~\ref{subsec:mixing}\unskip{} studies real–sim complementarity at the pretraining stage with the 4B proxy model on simulation benchmarks, we complement it with a task-level closed-loop study on a physical PiperX bimanual bowl-stacking task using an independent policy ($\pi_{0.5}$~\cite{intelligence2025pi05visionlanguageactionmodelopenworld}\unskip{}), providing physical-robot evidence across policy architectures.\par
{}\textbf{Closed-loop real-robot gains and semantic grounding.} Starting from 10 real trajectories (R10: 18 In-Distribution and 18 Unseen Color trials) or 50 real trajectories (R50: 18 trials each across In-Distribution, Unseen Color, and Unseen Order), two diagnostic rounds of targeted simulation collection and mixed fine-tuning~\cite{simrealcotraining}\unskip{} lift aggregate real-robot success to 77.8\%{} in both regimes—gains of +30.6 percentage points on R10 (\ensuremath{47.2\% \rightarrow 77.8\%}) and +40.7 percentage points on R50 (\ensuremath{37.0\% \rightarrow 77.8\%}), while maintaining 18/18 in-distribution accuracy on R50 with zero regression and unlocking unseen color (\ensuremath{2/18 \rightarrow 13/18}) and unseen stacking order (\ensuremath{0/18 \rightarrow 11/18}). A two-stage frozen-auxiliary-head semantic grounding probe (jointly fitting the shared vision-language backbone, action expert, and offline grounding head on \ensuremath{D_t}, then freezing the head and updating on \ensuremath{D_t + \Delta D_t}) raises overall Nearest-Anchor Accuracy from 51.7\%{} to 78.3\%{} (+26.6 percentage points), led by the unseen pink bowl (\ensuremath{15.0\% \rightarrow 95.0\%}), indicating that co-training on real and simulated data strengthens shared visual-language grounding rather than merely adding motor variation.\par
{}\textbf{Diagnostic targeting and cross-engine mixing.} Under matched simulation and training budgets, directing Round 2 collection toward diagnosed failure modes~\cite{guild,f4r}\unskip{} outperforms uniform allocation by +16.7 percentage points on both R50 Unseen Order and R10 Unseen Color (61.1\%{} versus 44.4\%{}). Starting from R10 with matched trajectory counts and training steps, mixing MuJoCo and Isaac Sim reaches 83.3\%{}, surpassing either single backend (72.2\%{} each) by +11.1 percentage points. Together with Section~\ref{subsec:mixing}\unskip{}, these task-level findings suggest a clear division of labor: real demonstrations anchor contact fidelity and in-distribution accuracy, whereas controllable, multi-engine simulation supplies combinatorial visual, semantic, and ordering diversity—most effectively under failure-driven collection and cross-engine mixing. Narrowing residual cross-backend rendering gaps, unifying non-rigid physics (deformables, cloth, and fluids), and automating long-tail physical evaluation remain open directions.

\fi
\ifrfwlive
  \markdownInput[rawAttribute=true,texMathDollars=true]{sections/05.md}
\else
\section{Proxy Model-Based Evaluation}\par
{}\label{sec:evaluation}\unskip{}\par
{}We examine how alignment, filtering, and large-scale pretraining affect transfer to new robots and environments.\par
{}
\subsection{Proxy Model and Unified Training Protocol}\par
{}\label{subsec:protocol}\unskip{}\par
{}We use \textbf{RFW-Baseline-4B}, a policy adapted from StarVLA~\citep{community2026starvla}\unskip{} with a Qwen3.5-4B~\citep{qwen3.5}\unskip{} backbone. We compare pretrained policies with a baseline trained directly on the same downstream demonstrations. We fine-tune for 50,000 steps on single-arm tasks and 100,000 on RoboTwin~\citep{chen2025robotwin}\unskip{}.\par
{}
 
\subsection{Evaluation Suite}\par
{}\label{subsec:eval-suite}\unskip{}\par
{}\textbf{Single-arm manipulation.} We evaluate the same checkpoint on LIBERO~\citep{liu2023libero}\unskip{}, LIBERO-Plus~\citep{fei2025libero}\unskip{}, LIBERO-Pro~\citep{zhou2025libero}\unskip{}, and LIBERO-MAX~\citep{zhang2026libero}\unskip{}. We fine-tune separately for VLA-Arena~\citep{zhang2025vla}\unskip{}.\par
{}\textbf{Bimanual manipulation.} RoboTwin50 uses 50 clean demonstrations per task. RoboTwin550 adds 500 randomized demonstrations per task. We test both policies in clean and randomized scenes.\par
{}\par
{}
 
\subsection{Data Processing: Alignment and Filtering}\par
{}\label{subsec:processing}\unskip{}\par
{}\textbf{Effect of data alignment.} For DROID~\citep{khazatsky2024droid}\unskip{} and the Franka subset of InternData-M1~\citep{chen2025internvla}\unskip{}, we compare the original (\emph{Native}) and shared (\emph{Aligned}) state and action representations using identical demonstrations within each source.\par
{}\begin{table}[H]
\centering\captionsetup{skip=4pt}
\caption{\textbf{Effect of representation alignment.} Bold marks the higher success rate (\%) for each source. $\Delta$ reports the change from Native to Aligned in percentage points (pp).}
\label{tab:rfw-alignment}

\fontsize{8.1}{10.3}\selectfont
\setlength{\tabcolsep}{1.6pt}
\renewcommand{\arraystretch}{1.14}
\definecolor{alignGain}{HTML}{00786E}
\definecolor{alignLoss}{HTML}{AB3F1B}
\begin{tabular*}{\linewidth}{@{\extracolsep{\fill}}ll*{10}{r}@{}}
\toprule
\multicolumn{2}{c}{Pretraining} & \multicolumn{3}{c}{LIBERO} & \multicolumn{2}{c}{LIBERO-MAX} & VLA-Arena & \multicolumn{2}{c}{RoboTwin50} & \multicolumn{2}{c}{RoboTwin550} \\
\cmidrule(r){1-2}\cmidrule(lr){3-5}\cmidrule(lr){6-7}\cmidrule(lr){8-8}\cmidrule(lr){9-10}\cmidrule(l){11-12}
Source & Variant & Original & Plus & Pro & Base & Dynamic & Overall & Clean & Randomized & Clean & Randomized \\
\midrule
\multicolumn{2}{@{}l}{Direct fine-tuning} & 97.70 & 87.37 & 59.18 & 62.06 & 47.26 & 73.67 & 64.48 & 6.78 & 83.30 & 82.50 \\
\midrule
\multirow{3}{*}{DROID} & Native & 98.75 & 91.67 & 61.78 & 74.76 & 58.86 & 74.12 & 70.60 & 17.20 & 90.22 & 89.38 \\
 & Aligned & \textbf{99.05} & \textbf{93.33} & \textbf{65.62} & \textbf{79.75} & \textbf{66.28} & \textbf{75.82} & \textbf{77.40} & \textbf{25.36} & \textbf{91.76} & \textbf{90.04} \\
 & $\Delta$ (pp) & \textcolor{alignGain}{$+0.30$} & \textcolor{alignGain}{$+1.66$} & \textcolor{alignGain}{$+3.84$} & \textcolor{alignGain}{$+4.99$} & \textcolor{alignGain}{$+7.42$} & \textcolor{alignGain}{$+1.70$} & \textcolor{alignGain}{$+6.80$} & \textcolor{alignGain}{$+8.16$} & \textcolor{alignGain}{$+1.54$} & \textcolor{alignGain}{$+0.66$} \\
\midrule
\multirow{3}{*}{InternData-M1} & Native & \textbf{97.55} & 86.17 & 58.69 & 69.19 & 51.05 & 70.12 & 70.10 & 13.44 & 90.36 & 89.22 \\
 & Aligned & 97.45 & \textbf{88.04} & \textbf{61.57} & \textbf{72.94} & \textbf{57.64} & \textbf{73.73} & \textbf{74.42} & \textbf{16.30} & \textbf{91.26} & \textbf{90.30} \\
 & $\Delta$ (pp) & \textcolor{alignLoss}{$-0.10$} & \textcolor{alignGain}{$+1.87$} & \textcolor{alignGain}{$+2.88$} & \textcolor{alignGain}{$+3.75$} & \textcolor{alignGain}{$+6.59$} & \textcolor{alignGain}{$+3.61$} & \textcolor{alignGain}{$+4.32$} & \textcolor{alignGain}{$+2.86$} & \textcolor{alignGain}{$+0.90$} & \textcolor{alignGain}{$+1.08$} \\
\bottomrule
\end{tabular*}
\end{table}
\unskip{}\par
{}For both DROID and InternData-M1, alignment generally improves transfer to single-arm and bimanual tasks (Table~\ref{tab:rfw-alignment}\unskip{}). The gains are particularly pronounced on LIBERO-MAX Dynamic and extend to both clean and randomized scenes in RoboTwin.\par
{}\textbf{Effect of data filtering.} We compare the full aligned DROID dataset with its filtered subset at a fixed pretraining budget, using identical demonstrations for fine-tuning.\par
{}\begin{table}[H]
\centering\captionsetup{skip=4pt,singlelinecheck=false}
\caption{\textbf{Effect of filtering DROID.} Changes in success are in percentage points.}
\label{tab:rfw-droid-filtering}

\fontsize{8.4}{10.6}\selectfont
\setlength{\tabcolsep}{2pt}
\renewcommand{\arraystretch}{1.12}
\definecolor{alignGain}{HTML}{00786E}
\definecolor{alignLoss}{HTML}{AB3F1B}
\begin{tabular*}{\linewidth}{@{\extracolsep{\fill}}lrrrrrrr@{}}
\toprule
\multicolumn{3}{c}{DROID pretraining data} & \multicolumn{5}{c}{Downstream success (\%)} \\
\cmidrule(r){1-3}\cmidrule(l){4-8}
Variant & Episodes & Hours & LIBERO-Pro & \shortstack[r]{LIBERO-MAX\\Dynamic} & VLA-Arena & \shortstack[r]{RoboTwin550\\Clean} & \shortstack[r]{RoboTwin550\\Randomized} \\
\midrule
Aligned & 91,933 & 492.3 & 65.62 & 66.28 & 75.82 & \textbf{91.76} & \textbf{90.04} \\
Filtered & 71,779 & 352.8 & \textbf{66.36} & \textbf{66.70} & \textbf{76.97} & 91.32 & 89.90 \\
\midrule
Change & $-20{,}154$ & $-139.5$ & \textcolor{alignGain}{$+0.74$} & \textcolor{alignGain}{$+0.42$} & \textcolor{alignGain}{$+1.15$} & \textcolor{alignLoss}{$-0.44$} & \textcolor{alignLoss}{$-0.14$} \\
\bottomrule
\end{tabular*}
\end{table}
\unskip{}\par
{}With 28.3\%{} fewer hours of DROID demonstrations for pretraining, the policy achieves comparable overall performance and higher success rates on several downstream benchmarks (Table~\ref{tab:rfw-droid-filtering}\unskip{}).\par
{}
 
\subsection{Data Scale, Sources, and Mixing}\par
{}\label{subsec:mixing}\label{subsec:e2e}\unskip{}\par
{}We pretrain RFW-Baseline-4B on 30 robot datasets, sampling single-arm and bimanual demonstrations equally. For each downstream dataset, we compare the pretrained policy with a baseline trained directly on the same demonstrations.\par
{}\begin{table}[H]
\centering\captionsetup{skip=4pt}
\caption{\textbf{Effect of large-scale pretraining.} RFW-Baseline-4B success (\%) with and without pretraining on 30 robot datasets. For each benchmark, \textbf{bold} marks the highest score in each column and \underline{underlining} marks the second-highest average.}
\label{tab:rfw-e2e-selected}
\fontsize{8.65}{9.95}\selectfont
\setlength{\parskip}{0pt}\setlength{\tabcolsep}{0pt}
\setlength{\aboverulesep}{1.05pt}\setlength{\belowrulesep}{1.05pt}\renewcommand{\arraystretch}{1.00}
\begin{tabular}{@{}>{\raggedright\arraybackslash}m{132pt}>{\centering\arraybackslash}m{68pt}>{\centering\arraybackslash}m{68pt}>{\centering\arraybackslash}m{68pt}>{\centering\arraybackslash}m{68pt}>{\centering\arraybackslash}m{50pt}@{}}
\toprule[.75pt]
{\bfseries LIBERO}~\citep{liu2023libero} & {\fontsize{8.4}{9.8}\selectfont\bfseries Spatial} & {\fontsize{8.4}{9.8}\selectfont\bfseries Object} & {\fontsize{8.4}{9.8}\selectfont\bfseries Goal} & {\fontsize{8.4}{9.8}\selectfont\bfseries Long} & {\fontsize{8.4}{9.8}\selectfont\bfseries Avg.} \\
\midrule[.36pt]
Evo-1~\citep{lin2026evo} & 92.70 & 97.70 & 96.30 & 92.30 & 94.80 \\
LA4VLA-1B (LA-VLA)~\citep{lin2026la4vla} & 95.80 & 97.40 & 98.50 & 93.40 & 96.28 \\
$\pi_{0.5}$~\citep{intelligence2025pi05visionlanguageactionmodelopenworld} & 98.80 & 98.20 & 98.00 & 92.40 & 96.90 \\
OpenVLA-OFT~\citep{kim2025fine} & 97.60 & 98.40 & 97.90 & 94.50 & 97.10 \\
X-VLA~\citep{zheng2026x} & 98.20 & 98.60 & 97.80 & {\bfseries 97.60} & 98.10 \\
SimVLA~\citep{luo2026simvlaattributinggainsvla} & {\bfseries 99.60} & 99.80 & {\bfseries 98.60} & 96.40 & \underline{98.60} \\
\midrule[.28pt]
RFW-Baseline-4B (direct FT) & 98.20 & 99.40 & 98.00 & 95.20 & 97.70 \\
\leavevmode\smash{\rlap{\color{black!5}\rule[-2.985pt]{454pt}{9.95pt}}}RFW-Baseline-4B (pretrained) & 99.00 & {\bfseries 100.00} & 98.40 & {\bfseries 97.60} & {\bfseries 98.75} \\
\textit{Gain (pp)} & {\color{teal!68!black}$+0.80$} & {\color{teal!68!black}$+0.60$} & {\color{teal!68!black}$+0.40$} & {\color{teal!68!black}$+2.40$} & {\color{teal!68!black}$+1.05$} \\
\end{tabular}\par\vspace{1pt}\begin{tabular}{@{}>{\raggedright\arraybackslash}m{132pt}>{\centering\arraybackslash}m{43pt}>{\centering\arraybackslash}m{39pt}>{\centering\arraybackslash}m{40pt}>{\centering\arraybackslash}m{37pt}>{\centering\arraybackslash}m{33pt}>{\centering\arraybackslash}m{38pt}>{\centering\arraybackslash}m{42pt}>{\centering\arraybackslash}m{50pt}@{}}
\midrule[.65pt]
{\bfseries LIBERO-Plus}~\citep{fei2025libero} & {\fontsize{8.4}{9.8}\selectfont\bfseries Camera} & {\fontsize{8.4}{9.8}\selectfont\bfseries Robot} & {\fontsize{8.4}{9.8}\selectfont\bfseries Lang.} & {\fontsize{8.4}{9.8}\selectfont\bfseries Light} & {\fontsize{8.4}{9.8}\selectfont\bfseries Bg.} & {\fontsize{8.4}{9.8}\selectfont\bfseries Noise} & {\fontsize{8.4}{9.8}\selectfont\bfseries Layout} & {\fontsize{8.4}{9.8}\selectfont\bfseries Avg.} \\
\midrule[.36pt]
Evo-1~\citep{lin2026evo} & 44.86 & 49.42 & 63.62 & 83.09 & 85.54 & 70.42 & 62.85 & 65.69 \\
OpenVLA-OFT~\citep{kim2025fine} & 56.40 & 31.90 & 79.50 & 88.70 & 93.30 & 75.80 & 74.20 & 71.40 \\
ABot-M0~\citep{yang2026abot} & 60.40 & 67.90 & 86.40 & 96.20 & 91.60 & 86.40 & 82.60 & 81.64 \\
$\pi_{0.5}$~\citep{intelligence2025pi05visionlanguageactionmodelopenworld} & 75.80 & 79.40 & 83.30 & 95.50 & 95.00 & 89.60 & 87.00 & 86.51 \\
QuoVLA~\citep{wang2026quovla} & 82.30 & {\bfseries 87.60} & 88.20 & {\bfseries 98.20} & 95.90 & 90.80 & {\bfseries 89.30} & \underline{90.33} \\
\midrule[.28pt]
RFW-Baseline-4B (direct FT) & 81.05 & 82.48 & 81.69 & 94.89 & 95.68 & 95.64 & 80.12 & 87.37 \\
\leavevmode\smash{\rlap{\color{black!5}\rule[-2.985pt]{454pt}{9.95pt}}}RFW-Baseline-4B (pretrained) & {\bfseries 94.29} & 82.62 & {\bfseries 91.34} & 97.18 & {\bfseries 99.04} & {\bfseries 98.02} & 86.56 & {\bfseries 92.72} \\
\textit{Gain (pp)} & {\color{teal!68!black}$+13.24$} & {\color{teal!68!black}$+0.14$} & {\color{teal!68!black}$+9.65$} & {\color{teal!68!black}$+2.29$} & {\color{teal!68!black}$+3.36$} & {\color{teal!68!black}$+2.38$} & {\color{teal!68!black}$+6.44$} & {\color{teal!68!black}$+5.35$} \\
\end{tabular}\par\vspace{1pt}\begin{tabular}{@{}>{\raggedright\arraybackslash}m{132pt}>{\centering\arraybackslash}m{56pt}>{\centering\arraybackslash}m{50pt}>{\centering\arraybackslash}m{58pt}>{\centering\arraybackslash}m{62pt}>{\centering\arraybackslash}m{46pt}>{\centering\arraybackslash}m{50pt}@{}}
\midrule[.65pt]
{\bfseries LIBERO-Pro}~\citep{zhou2025libero} & {\fontsize{8.4}{9.8}\selectfont\bfseries Original} & {\fontsize{8.4}{9.8}\selectfont\bfseries Object} & {\fontsize{8.4}{9.8}\selectfont\bfseries Position} & {\fontsize{8.4}{9.8}\selectfont\bfseries Semantic} & {\fontsize{8.4}{9.8}\selectfont\bfseries Task} & {\fontsize{8.4}{9.8}\selectfont\bfseries Avg.} \\
\midrule[.36pt]
OpenVLA~\citep{kim2024openvla} & 97.00 & 93.00 & 0.00 & 97.25 & 0.00 & 57.45 \\
SimVLA~\citep{luo2026simvlaattributinggainsvla} & 98.50 & 81.50 & 8.25 & {\bfseries 98.75} & 6.00 & 58.60 \\
$\pi_{0.5}$~\citep{intelligence2025pi05visionlanguageactionmodelopenworld} & 96.50 & {\bfseries 96.00} & {\bfseries 20.75} & 95.75 & 0.75 & \underline{61.95} \\
\midrule[.28pt]
RFW-Baseline-4B (direct FT) & 97.70 & 78.70 & 2.55 & 92.60 & 24.35 & 59.18 \\
\leavevmode\smash{\rlap{\color{black!5}\rule[-2.985pt]{454pt}{9.95pt}}}RFW-Baseline-4B (pretrained) & {\bfseries 98.75} & 85.50 & 14.30 & 97.55 & {\bfseries 26.50} & {\bfseries 64.52} \\
\textit{Gain (pp)} & {\color{teal!68!black}$+1.05$} & {\color{teal!68!black}$+6.80$} & {\color{teal!68!black}$+11.75$} & {\color{teal!68!black}$+4.95$} & {\color{teal!68!black}$+2.15$} & {\color{teal!68!black}$+5.34$} \\
\end{tabular}\par\vspace{1pt}\begin{tabular}{@{}>{\raggedright\arraybackslash}m{132pt}>{\centering\arraybackslash}m{136pt}>{\centering\arraybackslash}m{136pt}>{\centering\arraybackslash}m{50pt}@{}}
\midrule[.65pt]
{\bfseries LIBERO-MAX}~\citep{zhang2026libero} & {\fontsize{8.4}{9.8}\selectfont\bfseries Base} & {\fontsize{8.4}{9.8}\selectfont\bfseries Dynamic} & {\fontsize{8.4}{9.8}\selectfont\bfseries Avg.} \\
\midrule[.36pt]
X-VLA~\citep{zheng2026x} & 62.60 & 37.70 & 50.15 \\
OpenVLA-OFT~\citep{kim2025fine} & 64.30 & 43.20 & 53.75 \\
$\pi_{0.5}$~\citep{intelligence2025pi05visionlanguageactionmodelopenworld} & 79.70 & 65.70 & 72.70 \\
MolmoAct2~\citep{fang2026molmoact2} & 80.30 & 66.90 & \underline{73.60} \\
\midrule[.28pt]
RFW-Baseline-4B (direct FT) & 62.06 & 47.26 & 54.66 \\
\leavevmode\smash{\rlap{\color{black!5}\rule[-2.985pt]{454pt}{9.95pt}}}RFW-Baseline-4B (pretrained) & {\bfseries 84.16} & {\bfseries 69.39} & {\bfseries 76.78} \\
\textit{Gain (pp)} & {\color{teal!68!black}$+22.10$} & {\color{teal!68!black}$+22.13$} & {\color{teal!68!black}$+22.12$} \\
\end{tabular}\par\vspace{1pt}\begin{tabular}{@{}>{\raggedright\arraybackslash}m{132pt}>{\centering\arraybackslash}m{60pt}>{\centering\arraybackslash}m{74pt}>{\centering\arraybackslash}m{59pt}>{\centering\arraybackslash}m{79pt}>{\centering\arraybackslash}m{50pt}@{}}
\midrule[.65pt]
{\bfseries VLA-Arena}~\citep{zhang2025vla} & {\fontsize{8.4}{9.8}\selectfont\bfseries Safety} & {\fontsize{8.4}{9.8}\selectfont\bfseries Distractor} & {\fontsize{8.4}{9.8}\selectfont\bfseries Extrap.} & {\fontsize{8.4}{9.8}\selectfont\bfseries Long-horizon} & {\fontsize{8.4}{9.8}\selectfont\bfseries Avg.} \\
\midrule[.36pt]
OpenVLA-OFT~\citep{kim2025fine} & 43.20 & 52.30 & 30.40 & 26.70 & 39.90 \\
$\pi_{0}$~\citep{black2026pi0visionlanguageactionflowmodel} & 49.70 & 43.70 & 32.70 & 31.30 & 42.30 \\
$\pi_{0.5}$~\citep{intelligence2025pi05visionlanguageactionmodelopenworld} & 51.50 & 54.00 & 31.10 & 29.00 & 44.30 \\
VLAct~\citep{yang2026beyond} & 63.20 & 64.00 & 36.90 & 50.00 & 54.80 \\
\midrule[.28pt]
RFW-Baseline-4B (direct FT) & 72.00 & {\bfseries 95.33} & 62.89 & 71.00 & \underline{73.67} \\
\leavevmode\smash{\rlap{\color{black!5}\rule[-2.985pt]{454pt}{9.95pt}}}RFW-Baseline-4B (pretrained) & {\bfseries 73.87} & 92.67 & {\bfseries 74.00} & {\bfseries 76.00} & {\bfseries 77.52} \\
\textit{Gain (pp)} & {\color{teal!68!black}$+1.87$} & {\color{red!60!black}$-2.66$} & {\color{teal!68!black}$+11.11$} & {\color{teal!68!black}$+5.00$} & {\color{teal!68!black}$+3.85$} \\
\end{tabular}\par\vspace{1pt}\begin{tabular}{@{}>{\raggedright\arraybackslash}m{122pt}>{\centering\arraybackslash}m{30pt}>{\centering\arraybackslash}m{40pt}>{\centering\arraybackslash}m{30pt}@{}}
\midrule[.65pt]
{\bfseries RoboTwin50}~\citep{chen2025robotwin} & {\fontsize{8.4}{9.8}\selectfont\bfseries Clean} & {\fontsize{8.4}{9.8}\selectfont\bfseries Random} & {\fontsize{8.4}{9.8}\selectfont\bfseries Avg.} \\
\midrule[.36pt]
$\pi_{0}$~\citep{black2026pi0visionlanguageactionflowmodel} & 46.40 & 16.40 & 31.40 \\
Qwen3VL-OFT~\citep{yang2026beyond} & 61.70 & 10.50 & 36.10 \\
Evo-1~\citep{lin2026evo} & 65.74 & 12.46 & 39.10 \\
X-VLA~\citep{zheng2026x} & 70.00 & 39.00 & 54.50 \\
VLAct (OFT)~\citep{yang2026beyond} & 80.50 & 41.50 & \underline{61.00} \\
\midrule[.28pt]
RFW-Baseline-4B (direct FT) & 64.48 & 6.78 & 35.63 \\
\leavevmode\smash{\rlap{\color{black!5}\rule[-2.985pt]{222pt}{9.95pt}}}RFW-Baseline-4B (pretrained) & {\bfseries 80.88} & {\bfseries 45.50} & {\bfseries 63.19} \\
\textit{Gain (pp)} & {\color{teal!68!black}$+16.40$} & {\color{teal!68!black}$+38.72$} & {\color{teal!68!black}$+27.56$} \\
\bottomrule[.75pt]
\end{tabular}\hspace{10pt}\begin{tabular}{@{}>{\raggedright\arraybackslash}m{122pt}>{\centering\arraybackslash}m{30pt}>{\centering\arraybackslash}m{40pt}>{\centering\arraybackslash}m{30pt}@{}}
\midrule[.65pt]
{\bfseries RoboTwin550}~\citep{chen2025robotwin} & {\fontsize{8.4}{9.8}\selectfont\bfseries Clean} & {\fontsize{8.4}{9.8}\selectfont\bfseries Random} & {\fontsize{8.4}{9.8}\selectfont\bfseries Avg.} \\
\midrule[.36pt]
$\pi_{0}$~\citep{black2026pi0visionlanguageactionflowmodel} & 65.90 & 58.40 & 62.15 \\
X-VLA~\citep{zheng2026x} & 72.80 & 72.80 & 72.80 \\
StarVLA-FAST~\citep{community2026starvla} & 72.50 & 83.20 & 77.85 \\
$\pi_{0.5}$~\citep{intelligence2025pi05visionlanguageactionmodelopenworld} & 82.70 & 76.80 & 79.75 \\
Evo-1~\citep{lin2026evo} & 85.02 & 83.22 & \underline{84.12} \\
\midrule[.28pt]
RFW-Baseline-4B (direct FT) & 83.30 & 82.50 & 82.90 \\
\leavevmode\smash{\rlap{\color{black!5}\rule[-2.985pt]{222pt}{9.95pt}}}RFW-Baseline-4B (pretrained) & {\bfseries 91.34} & {\bfseries 90.24} & {\bfseries 90.79} \\
\textit{Gain (pp)} & {\color{teal!68!black}$+8.04$} & {\color{teal!68!black}$+7.74$} & {\color{teal!68!black}$+7.89$} \\
\bottomrule[.75pt]
\end{tabular}
\end{table}
\unskip{}\par
{}Pretraining improves mean success across all seven evaluations (Table~\ref{tab:rfw-e2e-selected}\unskip{}). The gains are most pronounced when test conditions differ from those seen during fine-tuning, suggesting that exposure to diverse robot demonstrations helps the policy apply familiar skills in new settings.\par
{}\Needspace{9\baselineskip}\unskip{}\par
{}
 
\subsection{Human Video Co-Pretraining}\par
{}\label{subsec:ego}\unskip{}\par
{}Human demonstrations show how objects move but provide neither robot states nor robot action labels. We use the motion of tracked scene points as a shared training signal (Figure~\ref{fig:exp-ego-overview}\unskip{}). For each observation we track a \ensuremath{16\times16} grid of image points and their depth over the next 50 frames~\citep{lu2026track4world}\unskip{}. We keep points with at least ten valid future steps, normalize displacements per source, and fit each trace with a cubic B-spline with \ensuremath{10\times3} control points.\par
{}\begin{figure}[t]
\centering
\includegraphics[width=\linewidth]{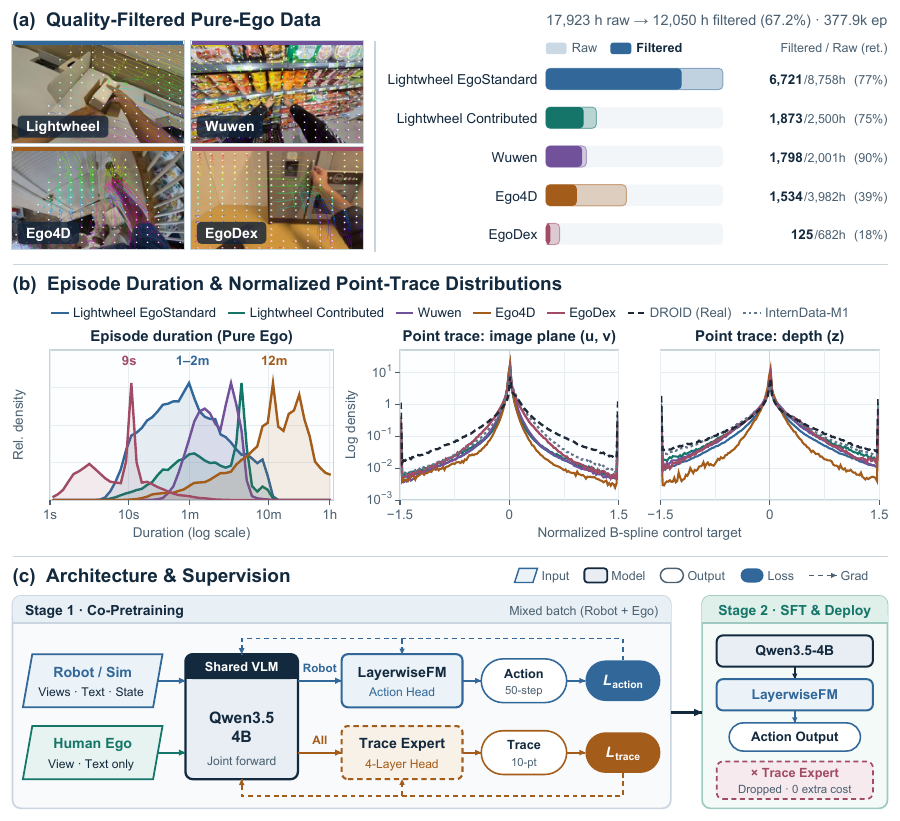}
\caption{Human video data and shared motion supervision. (a) Examples of point traces over 50 future frames from 256 anchors, alongside the number of hours before and after filtering for each source. (b) Episode lengths and normalized B-spline displacements for human and robot videos. The horizontal and vertical image coordinates $u, v$ and depth $z$ are clipped to $[-1.5, 1.5]$. (c) The action head learns from robot records. The Trace Expert learns from both robot and human records. We remove the Trace Expert before downstream fine-tuning and deployment.}
\label{fig:exp-ego-overview}
\end{figure}
\unskip{}\par
{}\textbf{Shared supervision.} In the EgoDex ablations, each update combines 1,536 robot and 1,536 human records. Both pass through the same backbone. A four-layer Trace Expert learns to predict point trajectories on both streams, while the action head learns from robot records alone~\citep{lee2026mu0scalable3dinteractiontrace}\unskip{}. We remove the Trace Expert before fine-tuning, leaving the architecture and inference cost of RFW-Baseline-4B unchanged.\par
{}\textbf{Video screening.} The five video sources in Figure~\ref{fig:exp-ego-overview}\unskip{}(a) are Lightwheel EgoStandard~\citep{lightwheel2026egosuite}\unskip{}, Lightwheel Contributed, Wuwen, Ego4D~\citep{grauman2022ego4d}\unskip{}, and EgoDex~\citep{hoque2026egodexlearningdexterousmanipulation}\unskip{}. Across the selected subsets, quality filtering and training data selection remove 32.8\%{} of the original recording time. The share removed ranges from 10\%{} to 82\%{} across sources.\par
{}We use only EgoDex for the ablations below. We pair aligned DROID with unfiltered EgoDex (E1), video-quality-filtered EgoDex (E2), or a stricter subset (E2+) that adds hand-visibility and camera-motion gates on top of E2, and pair aligned InternData-M1 Franka with unfiltered EgoDex (E3). Specifically, E2+ requires at least one detected hand in over 85\%{} of sampled frames, a mean camera displacement below 5.5\%{} of the longer image side, and fewer than 75\%{} of reliable frame pairs exceeding the 2\%{} large-motion threshold—jointly bounding large-motion frequency and average amplitude while keeping the manipulation workspace in view. Video-quality filtering (E2) retains 41,782 of 286,727 episodes and 124.7 of 682.2 hours (14.57\%{} of episodes and 18.28\%{} of frames), and E2+ retains 38,472 episodes and 117.7 hours (13.42\%{} of episodes and 17.26\%{} of frames).\par
{}\begin{table}[H]
\centering
\caption{Aligned DROID~\citep{khazatsky2024droid} with filtered EgoDex~\citep{hoque2026egodexlearningdexterousmanipulation} (E2, 17,307 updates). Success rates are percentages. Differences ($\Delta$) are in percentage points relative to direct fine-tuning (Base) and aligned DROID alone.}
\label{tab:exp-ego-droid}
\small
\begin{tabular*}{\linewidth}{@{\extracolsep{\fill}}lrrrrr@{}}
\toprule
Metric & Baseline & DROID~\citep{khazatsky2024droid} & Cleaned E2 & $\Delta$ Base & $\Delta$ DROID \\
\midrule
LIBERO~\citep{liu2023libero} & 97.70 & 99.05 & 98.85 & $+1.15$ & $-0.20$ \\
LIBERO-Plus~\citep{fei2025libero} & 87.37 & 93.33 & 93.26 & $+5.89$ & $-0.07$ \\
VLA-Arena~\citep{zhang2025vla} & 73.67 & 75.82 & 78.27 & $+4.60$ & $+2.45$ \\
MetaWorld~\citep{yu2020meta} & 85.68 & 87.33 & 85.86 & $+0.18$ & $-1.47$ \\
LIBERO-Pro~\citep{zhou2025libero} & 59.18 & 65.62 & 66.37 & $+7.19$ & $+0.75$ \\
\bottomrule
\end{tabular*}
\end{table}
\unskip{}\par
{}\textbf{DROID with filtered video.} At 17,307 updates, E2 covers approximately one pass over DROID. It exceeds direct fine-tuning on all five benchmarks in Table~\ref{tab:exp-ego-droid}\unskip{}. Against aligned DROID alone, E2 improves VLA-Arena by 2.45 points and LIBERO-Pro by 0.75 points. LIBERO and Plus remain within 0.20 points, and MetaWorld falls by 1.47. The intermediate checkpoint at 10,000 updates reaches 78.79\%{} on VLA-Arena and 67.02\%{} on Pro.\par
{}\begin{table}[H]
\centering\captionsetup{skip=3pt}
\caption{Aligned InternData-M1~\citep{chen2025internvla} with unfiltered EgoDex~\citep{hoque2026egodexlearningdexterousmanipulation} (E3, 22,000 updates). Success rates are percentages. Differences ($\Delta$) are in percentage points relative to direct fine-tuning (Base) and aligned InternData-M1 alone (M1).}
\label{tab:exp-ego-intern}
\small\renewcommand{\arraystretch}{0.94}
\begin{tabular*}{\linewidth}{@{\extracolsep{\fill}}lrrrrr@{}}
\toprule
Metric & Baseline & M1~\citep{chen2025internvla} & Full E3 & $\Delta$ Base & $\Delta$ M1 \\
\midrule
LIBERO~\citep{liu2023libero} & 97.70 & 97.45 & 97.60 & $-0.10$ & $+0.15$ \\
LIBERO-Plus~\citep{fei2025libero} & 87.37 & 88.04 & 89.73 & $+2.36$ & $+1.69$ \\
MetaWorld~\citep{yu2020meta} & 85.68 & 87.48 & 87.14 & $+1.46$ & $-0.34$ \\
LIBERO-Pro~\citep{zhou2025libero} & 59.18 & 61.57 & 61.41 & $+2.23$ & $-0.16$ \\
MAX Base~\citep{zhang2026libero} & 62.06 & 72.94 & 74.31 & $+12.25$ & $+1.37$ \\
MAX Dynamic~\citep{zhang2026libero} & 47.26 & 57.64 & 57.83 & $+10.57$ & $+0.19$ \\
\bottomrule
\end{tabular*}
\end{table}
\unskip{}\par
{}\textbf{InternData-M1 with unfiltered video.} At 22,000 updates, E3 gains 12.25 points on MAX Base and 10.57 on Dynamic over direct fine-tuning (Table~\ref{tab:exp-ego-intern}\unskip{}). Against aligned InternData-M1 alone, these margins narrow to 1.37 and 0.19 points. The comparison with robot-only pretraining also changes the number of robot samples, limiting how much of the difference we can attribute to human video.\par
{}\begin{table}[H]
\centering\captionsetup{skip=3pt}
\caption{Effect of filtering EgoDex~\citep{hoque2026egodexlearningdexterousmanipulation} at 17,307 updates with aligned DROID~\citep{khazatsky2024droid}. E2 applies video-quality filtering; E2+ adds hand-presence and camera-motion thresholds. Success rates are percentages. Differences ($\Delta$) are in percentage points relative to Full E1.}
\label{tab:exp-ego-filter}
\small\renewcommand{\arraystretch}{0.94}
\begin{tabular*}{\linewidth}{@{\extracolsep{\fill}}lrrrrr@{}}
\toprule
Metric & Full E1 & Cleaned E2 & Cleaned E2+ & $\Delta$ E2 & $\Delta$ E2+ \\
\midrule
LIBERO~\citep{liu2023libero} & 97.50 & 98.85 & 98.40 & $+1.35$ & $+0.90$ \\
LIBERO-Plus~\citep{fei2025libero} & 92.65 & 93.26 & 91.97 & $+0.61$ & $-0.68$ \\
VLA-Arena~\citep{zhang2025vla} & 75.82 & 78.27 & 76.06 & $+2.45$ & $+0.24$ \\
MetaWorld~\citep{yu2020meta} & 86.46 & 85.86 & 86.87 & $-0.60$ & $+0.41$ \\
LIBERO-Pro~\citep{zhou2025libero} & 65.54 & 66.37 & 65.99 & $+0.83$ & $+0.45$ \\
\bottomrule
\end{tabular*}
\end{table}
\unskip{}\par
{}\textbf{Filtering the human stream.} To compare E1, E2, and E2+, we fix the DROID stream, the mixing ratio, and the budget of 17,307 updates (Table~\ref{tab:exp-ego-filter}\unskip{}). Both filtered variants improve four of five scores over unfiltered E1, and a filtered variant achieves the highest score on every benchmark. Video-quality filtering (E2) leads on VLA-Arena (\ensuremath{+2.45} points, from 75.82\%{} to 78.27\%{}), LIBERO (\ensuremath{+1.35}), LIBERO-Pro (\ensuremath{+0.83}), and LIBERO-Plus (\ensuremath{+0.61}), with a 0.60-point decrease on MetaWorld. Adding hand-presence and camera-motion thresholds (E2+) maintains gains on LIBERO (\ensuremath{+0.90}), LIBERO-Pro (\ensuremath{+0.45}), and VLA-Arena (\ensuremath{+0.24}) while reversing the MetaWorld drop (\ensuremath{+0.41}, reaching 86.87\%{}), at the cost of a 0.68-point decrease on LIBERO-Plus. Under the fixed update budget, filtering increases EgoDex reuse from 0.72 passes (E1) to 3.95 (E2) and 4.18 (E2+), so these comparisons reflect both selection criteria and repeated exposure.\par
{}\begin{table}[H]
\centering\captionsetup{skip=3pt}
\caption{Multi-source co-pretraining on filtered real, simulated, and human video data (16,000 updates). Success rates are percentages. Differences ($\Delta$) are in percentage points relative to direct fine-tuning (Base).}
\label{tab:exp-ego-scale}
\small\renewcommand{\arraystretch}{0.94}
\begin{tabular*}{\linewidth}{@{\extracolsep{\fill}}lrrr@{}}
\toprule
Metric & Baseline & Real + Sim + Ego & $\Delta$ Base \\
\midrule
LIBERO~\citep{liu2023libero} & 97.70 & 98.30 & $+0.60$ \\
LIBERO-Plus~\citep{fei2025libero} & 87.37 & 90.62 & $+3.25$ \\
VLA-Arena~\citep{zhang2025vla} & 73.67 & 76.12 & $+2.45$ \\
MetaWorld~\citep{yu2020meta} & 85.68 & 86.32 & $+0.64$ \\
LIBERO-Pro~\citep{zhou2025libero} & 59.18 & 62.24 & $+3.06$ \\
MAX Base~\citep{zhang2026libero} & 62.06 & 76.09 & $+14.03$ \\
MAX Dynamic~\citep{zhang2026libero} & 47.26 & 61.08 & $+13.82$ \\
\bottomrule
\end{tabular*}
\end{table}
\unskip{}\par
{}\textbf{Scaling to multi-source mixtures.} Beyond the EgoDex ablations, we scale joint pretraining to over 15,000 hours of quality-filtered real-robot demonstrations, simulated trajectories, and all five human video sources in Figure~\ref{fig:exp-ego-overview}\unskip{}(a). Training runs on 192 GPUs with a global batch size of 1,536 and a 7:3 sampling ratio between robot and human records. At 16,000 updates, the multi-source initialization outperforms direct fine-tuning across all seven metrics in Table~\ref{tab:exp-ego-scale}\unskip{}, led by gains of 14.03 points on MAX Base and 13.82 on MAX Dynamic, alongside improvements of 3.25 points on LIBERO-Plus, 3.06 on LIBERO-Pro, and 2.45 on VLA-Arena.\par
{}\Needspace{6\baselineskip}\unskip{}\par
{}
 
\subsection{What Makes Good Embodied Data?}\par
{}\label{subsec:findings}\unskip{}\par
{}\textbf{Consistency enables transfer.} Aligning state and action representations across datasets helps policies transfer skills across robot embodiments. The benefits are especially apparent when the environment changes during task execution.\par
{}\textbf{Data quality matters beyond quantity.} At a fixed pretraining budget, a carefully filtered subset of demonstrations can match or exceed the performance of the full dataset on downstream tasks. The value of a dataset depends on the quality of the supervision it provides as well as its size.\par
{}\textbf{Pretraining on diverse data supports generalization.} Pretraining on diverse robot demonstrations is particularly helpful when fine-tuning data provide limited coverage of the conditions a policy encounters at test time. For example, policies fine-tuned only on clean demonstrations benefit substantially from pretraining when evaluated in randomized scenes.\par
{}\textbf{Human videos provide complementary supervision.} Tracking motion in human demonstrations provides a learning signal even without robot action labels. The benefits of this additional supervision vary with video quality and the downstream task.

\fi
\endgroup
\ifrfwlive
  \markdownInput[rawAttribute=true,texMathDollars=true]{sections/06.md}
\else
\section{Discussion and Conclusion}\par
{}\label{sec:discussion}\unskip{}\par
{}
\subsection{Practical Recommendations}\par
{}When adding a dataset, begin with a few demonstrations that distinguish competing interpretations of its fields. A translation with little wrist rotation can conceal an incorrect reference point; a pronounced rotation makes the difference measurable. Gripper commands and feedback agree when the jaws are fully open or closed, so the transition between them is more informative, and for image orientation a landmark far from the centerline distinguishes an image from its reflection. Sequence checks and distributional comparisons can then reveal inconsistencies that the examples missed.\par
{}When selecting demonstrations, prioritize errors that directly break the correspondence between observations and actions—record-length mismatches, reversed timestamps, undecodable video. For detours, pauses, abrupt changes, and tracking errors, retain the flagged locations and inspect the surrounding behavior, and on challenging tasks compare how often the data cover approach, contact, retries, and recovery before and after filtering.\par
{}When choosing data and training budgets, include the changes expected at deployment in the validation set. Keeping several checkpoints and evaluating each at the same fine-tuning budget lets the choice of training duration reflect the intended task, and any choice made using target-task performance needs a separate evaluation set.\par
{}
 
\subsection{Limitations and Scope}\par
{}Our primary comparisons use DROID and the Franka subset of InternData-M1, which cover only part of the diversity of robot arms, dexterous hands~\citep{isaaclab,roboverse,cheng2026evo}\unskip{}, and mobile manipulators; the grasp center and opening axis used here are appropriate for parallel grippers, and more complex end effectors may require different interaction points~\citep{hoque2026egodexlearningdexterousmanipulation,li2026passive}\unskip{}. The proxy-model evaluation results reported in Section~\ref{sec:evaluation}\unskip{} come from simulation benchmarks; sensor latency, contact dynamics, and control errors on physical robots require the real-robot evaluation track to be completed. The experiments compare complete data preparation and training configurations: filtering changes the population, sample reuse, and normalization statistics simultaneously, and the training mixtures differ in data volume and task composition. A single training seed cannot quantify variation across runs. The vendor-level dataset statistics are reserved for the next revision.\par
{}
 
\subsection{Conclusion}\par
{}\par
{}RoboFlywheel connects the physical meaning of robot demonstrations to decisions about which data to use for training, and makes those decisions reproducible, comparable, and open. The dataset component aggregates over 156,500 hours of multi-source embodied experience with explicit diversity analysis; the recipe component standardizes, assesses, annotates, filters; the simulation component will extend it with controllable generation; and the proxy-model evaluation pipeline turns every data choice into measured downstream evidence.\par
{}Model architectures and technical paradigms will keep iterating, but understanding of data should accumulate. Our findings—that consistent physical semantics precede scale, that quality must be judged under deployment-time changes, that real, simulated, and human data are complementary, and that supervision and budget interact with selection—are properties of the data, not of one model. By opening its data, tools, experiments, and conclusions, RoboFlywheel aims to move embodied data research from experience-driven practice toward systematic empirical study, so that knowledge of what makes good embodied data becomes a public asset, continuously accumulated and refined by the community across paradigm shifts.\par
{}\Needspace{25\baselineskip}\unskip{}

\fi
\section*{Authors}
\phantomsection\addcontentsline{toc}{section}{Authors}

Zenan Meng$^{1}$, Hu Wei$^{1}$

\medskip\noindent\textbf{RoboFlywheel-Recipe}\par\nobreak
Tao Lin$^{1,2}$, Yuxin Du$^{1,2}$, Qianli Zhang$^{1,4}$, Zile Zhong$^{1,2}$, Haoxiao Wang$^{1,4}$, 
Qianhang Luo$^{2}$, Yifan Jin$^{2}$, Zewei Ye$^{2}$, Cong Yan$^{1}$, Yanpeng Liu$^{1}$, Zihao Nan$^{1}$, 
Feiran Wu$^{1}$, Yuqian Fu$^{8}$, Gen Li$^{9}$, Bo Zhao$^{2}$

\medskip\noindent\textbf{RoboFlywheel-Sim}\par\nobreak
Zimeng Zeng$^{1}$, Ding Pan$^{1,4}$, Weiyi Lin$^{1}$, Jiawei Weng$^{1}$, Minghu Wu$^{1}$, Jiarui Guo$^{1,5}$,
Yuanbo Lyu$^{1}$, Saining Zhang$^{6}$, Jingrun Du$^{1,3}$, Junhao Chen$^{3}$, Hao Zhao$^{3}$, Chaojian Li$^{7}$

\medskip\noindent\textbf{Contributors}\par\nobreak
Wentao Lu$^{1}$, Wentian Shen$^{1}$, Tong Zhu$^{1}$, Lan Yang$^{1}$, Jiancheng Zhu$^{1}$

\begingroup
\let\thefootnote\relax
\footnote{$^{1}$ Alibaba Group \quad $^{2}$ Shanghai Jiao Tong University \quad $^{3}$ Tsinghua University \quad $^{4}$ Zhejiang University \quad $^{5}$ Northeastern University \quad $^{6}$ Nanyang Technological University \quad $^{7}$ The Hong Kong University of Science and Technology \quad $^{8}$ King Abdullah University of Science and Technology \quad $^{9}$ Hunan University}
\endgroup

\ifrfwlive
  \markdownInput[rawAttribute=true,texMathDollars=true]{sections/07.md}
\else
\section*{Acknowledgment}\unskip{}
{}\phantomsection\addcontentsline{toc}{section}{Acknowledgment}\unskip{}\par
{}We gratefully acknowledge our eight industry partners—BODENAI, Lightwheel AI, DataOcean AI, Jingshuo.ai, NOITOM Robotics, RealMan Robotics, WuwenAI, and MolarData Intelligence—whose contributed robot demonstrations form the backbone of the RoboFlywheel-Dataset. Their collection campaigns across diverse embodiments, scenes, and task families, and their willingness to submit deliveries to a shared governance and quality-filtering pipeline, make the cross-vendor comparisons and reproducible recipes in this report possible. We thank them for the engineering effort behind every delivered hour of data and for their commitment to open, cumulative embodied-data research.\par
{}We also thank our academic partners for their collaboration on the evaluation methodology and the proxy-model studies, and the broader open-source community whose datasets and benchmarks underpin the experiments reported here.

\fi
\nocite{*}
\bibliographystyle{unsrtnat}
\bibliography{recipe_references,sim_references,references}
\clearpage
\appendix
\fontsize{9.5}{11.5}\selectfont
\setlength{\parskip}{3pt}
\setlength{\abovedisplayskip}{5pt}
\setlength{\belowdisplayskip}{5pt}
\setlength{\abovedisplayshortskip}{3pt}
\setlength{\belowdisplayshortskip}{3pt}
\section*{Appendix}
\phantomsection\addcontentsline{toc}{section}{Appendix}
\ifrfwlive
  \markdownInput[rawAttribute=true,texMathDollars=true]{sections/appendix.md}
\else
\section{Implementation of Data Alignment}\par
{}\label{app:alignment}\unskip{}\par
{}We express the pose of the grasp center \ensuremath{G} in the robot base frame \ensuremath{B}. Let \ensuremath{T_{XY}} map coordinates from frame \ensuremath{Y} to frame \ensuremath{X}. The recording gives the pose of the end-effector frame \ensuremath{E} in the source frame \ensuremath{S}. We compose this pose with the source-to-base transform and the offset from the recorded frame to the grasp center.\par
{}\begin{equation}
T_{BG}(t)=T_{BS}\,T_{SE}(t)\,T_{EG}.
\label{eq:frame-composition}
\end{equation}
\unskip{}\par
{}The transformation \ensuremath{T_{EG}} accounts for both the position of the midpoint between the finger pads and the orientation of the tool axes. We apply it before computing displacements, since a wrist rotation can change the offset in the base frame.\par
{}
 
\section{Episode Quality Scores}\par
{}\label{app:quality}\unskip{}\par
{}Figure~\ref{fig:qc-pipeline}\unskip{} illustrates how the same nine checks apply to two aligned demonstrations. The second demonstration passes the image and video checks but fails the motion trend check. The example shows why a visually clear recording can still be excluded by a trajectory check.\par
{}\begingroup\let\rfwSavedFigure\figure\renewcommand{\figure}[1][]{\rfwSavedFigure[H]}\unskip{}\par
{}\begin{figure}[t]
\centering
\includegraphics[width=\linewidth]{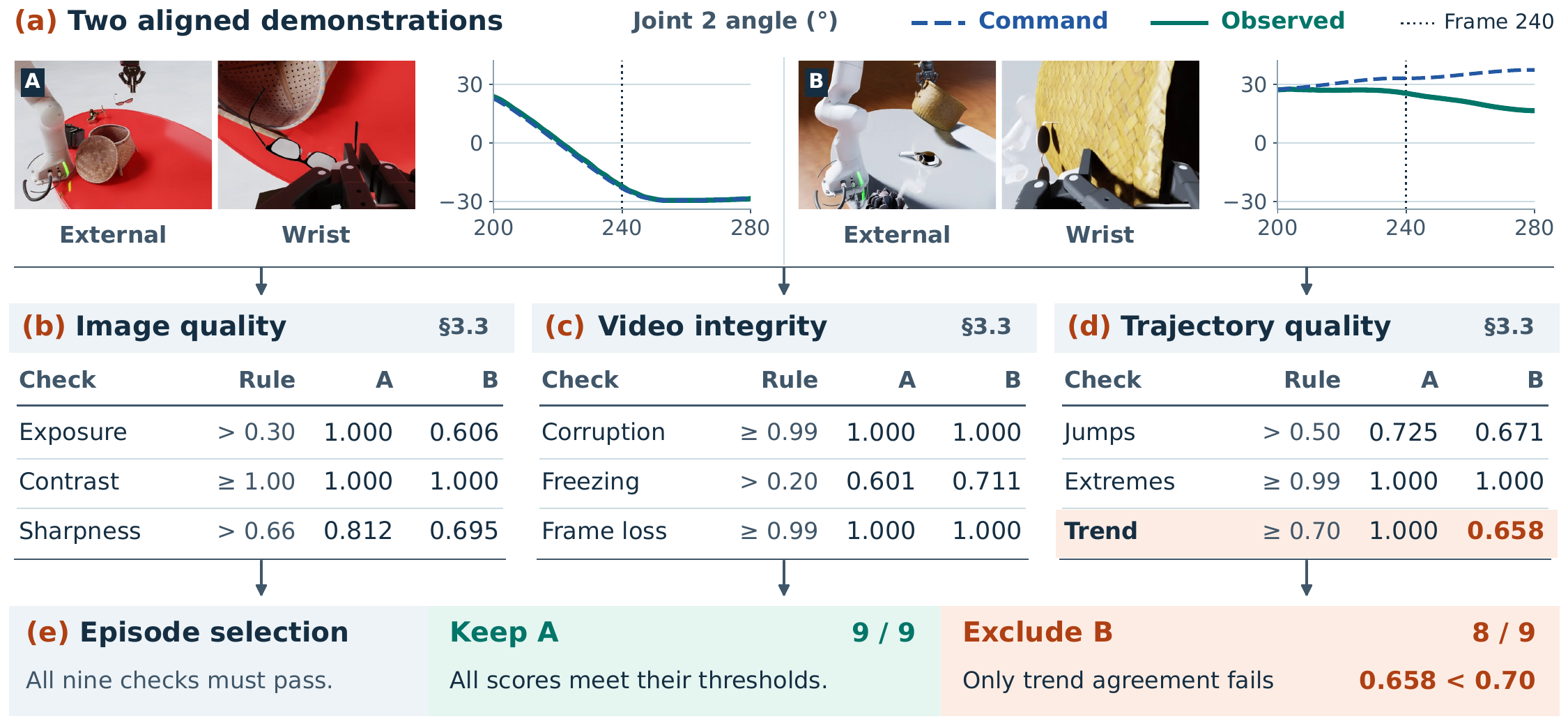}
\caption{\textbf{From aligned demonstrations to episode selection.} (a) Two demonstrations from the 30 Hz Franka subset of InternData-M1. Both views show frame 240. The curves show joint 2 on the same scale. (b–d) Each row gives the threshold used for this subset and the two episode scores. (e) A passes all nine checks. B fails only the motion trend check. Scores are rounded for display.}
\label{fig:qc-pipeline}
\end{figure}
\unskip{}\par
{}\endgroup\clearpage\unskip{}

\fi
\section*{C  Example Recipe for Robot and Egocentric Data}
\phantomsection\label{app:example-recipe}
\addcontentsline{toc}{section}{Example Recipe for Robot and Egocentric Data}

The \texttt{baseline} and \texttt{weighted} mixtures correspond to Mix A and Mix B in Figure~\ref{fig:recipe-architecture}. Both use the same source Catalogs, filters, retention fractions, and sampling seeds. The second mixture inherits the selection rules of the first and overrides only the source weights.

The paths are relative to the YAML file. The egocentric pipeline uses the \texttt{hand\_detection} extension registered with Govern. The recipe ends after Mix, leaving sample preparation to the training program.

\begin{lstlisting}[
  language=yaml,
  basicstyle=\small\ttfamily,
  columns=fullflexible,
  keepspaces=true,
  showstringspaces=false,
  keywordstyle=\color{aidataorange}\bfseries,
  morekeywords={recipe,govern,mixes,training},
  frame=lines,
  rulecolor=\color{black!25},
  framesep=5pt
]
recipe: {name: real_ego_mix, schema_version: '1.0'}
govern:
  real:
    reader: {type: lerobot, paths: [./data/real]}
    pipeline:
      - video_quality: {}
      - action_trajectory_quality: {}
        outputs:
          scores: [{key: action_sudden_change_score, catalog_visible: true}]
    writer: &publish {type: governance_sidecar, catalog: {enabled: true}}
  ego:
    reader: {type: lerobot, paths: [./data/ego]}
    pipeline:
      - video_quality: {}
      - hand_detection: {sample_interval_seconds: 1.0}
        outputs:
          scores: [{key: hand_presence_ratio, catalog_visible: true}]
    writer: *publish
mixes:
  baseline:
    sources:
      - &robot
        use: real
        where: {column: action_sudden_change_score, op: ge, value: 0.5}
        frac: 0.1
        seed: 42
        weight: 0.7
      - &human
        use: ego
        where: {column: hand_presence_ratio, op: ge, value: 0.6}
        frac: 0.5
        seed: 42
        weight: 0.3
  weighted:
    sources:
      - {<<: *robot, weight: 0.2}
      - {<<: *human, weight: 0.8}
training: {}
\end{lstlisting}

\end{document}